\documentclass[journal,a4paper]{IEEEtran}

\usepackage[hidelinks]{hyperref}
\hypersetup{pdftitle={Transformer-Based Crop Yield Prediction Using Multivariate Time Series Datasets},
	pdfauthor={Roshan Kumar Gupta, Manisha Samal, Sreedeepthi Ramanath, Fayaz Ali, Radu Timofte}}
\usepackage{xurl}
\usepackage[cmex10]{amsmath}
\usepackage{amssymb,amsfonts}
\usepackage{dblfloatfix}
\usepackage[ruled,vlined]{algorithm2e}
\usepackage{graphicx}
\graphicspath{{Figures/PDF/}{Figures/PNG/}}
\usepackage{booktabs}
\usepackage{array}
\usepackage{multirow}
\usepackage{siunitx}
\usepackage[numbers,compress]{natbib}
\usepackage{bm}
\usepackage{tikz}
\usetikzlibrary{arrows.meta,positioning}

\renewcommand{\dbltopfraction}{0.92}

\newcommand{\yf}{YieldFormer-DE}
\newcommand{\pp}{\,pp}

\newcolumntype{L}[1]{>{\raggedright\arraybackslash}p{#1}}

\renewcommand\IEEEkeywordsname{Keywords}
\usepackage{etoolbox}
\makeatletter 
\patchcmd{\abstract}{\bfseries\textit{\abstractname}---\relax}{\textbf{\abstractname.}\ \relax}{}{\PackageWarning{main}{abstract patch failed}}
\patchcmd{\IEEEkeywords}{\bfseries\textit{\IEEEkeywordsname}---\relax}{\bfseries\IEEEkeywordsname.\ \relax}{}{\PackageWarning{main}{keywords patch failed}}
\AtBeginEnvironment{table}{}
\AtBeginEnvironment{table*}{}
\makeatother
\definecolor{winours}{RGB}{0,125,60}
\definecolor{wintheirs}{RGB}{200,30,30}
\newcommand{\winbox}[2]{{\setlength{\fboxsep}{1.3pt}\setlength{\fboxrule}{0.8pt}\hspace*{-2.1pt}\smash{\fcolorbox{#1}{white}{\textbf{#2}}}\hspace*{-2.1pt}}}
\newcommand{\ours}[1]{\winbox{winours}{#1}}
\newcommand{\theirs}[1]{\winbox{wintheirs}{#1}}
\begin{document}
\bstctlcite{IEEEexample:BSTcontrol}

\title{CropYield-Bench: A Benchmark for Multivariate Time Series-Based Crop Yield Forecasting}

\author{Roshan Kumar Gupta, Manisha Samal, Sreedeepthi Ramanath, Radu Timofte\textsuperscript{*} and Fayaz Ali Dharejo%
\thanks{\textsuperscript{*}Corresponding authors: Radu Timofte 

}
\\[3pt]
{\normalsize Computer Vision Lab, CAIDAS, Julius-Maximilians-Universit\"at W\"urzburg, W\"urzburg, Germany}}

\maketitle

\begin{abstract}
District yield models are often tested on one to three years and scored with pooled $R^2$, which mostly measures how districts differ. We release a German district yield benchmark: a public daily panel for ten field crops in 367 districts (2000--2025) with 69,418 official yields; a strict rolling protocol that predicts each year from 2010 to 2025 with models trained up to two seasons earlier; season-end and in-season tasks; and an evaluator with fixed folds. As the main baseline, \yf{}, an ensemble of three time-series transformers (iTransformer, Temporal Fusion Transformer, PatchTST) with a district error memory, has a mean absolute percentage error of 11.2\,\% in a retrospective test on 2016--2025, years that also informed the first model versions, against 13.8\,\% for the 5-year average. Gradient boosting on the same inputs is level and an untuned LSTM 0.6 points behind, so the transformers are competitive, not clearly better. About three quarters of the gain over the district normal is the national and state swing between good and poor years. Retrained on the splits of two published German studies and one operational system built on the second, the ensemble leads in five of eight cases. Data, code, models and the evaluator are public.
\end{abstract}


\noindent{\small\textbf{Code, data and dashboard.} {\color{blue!55!black}\href{https://github.com/roshangupta00750/transformer-based-crop-yield-prediction}{GitHub} \textperiodcentered{} \href{https://huggingface.co/datasets/Roshangupta007/YieldFormer-DE-data}{Hugging Face dataset} \textperiodcentered{} \href{https://huggingface.co/Roshangupta007/YieldFormer-DE}{trained models} \textperiodcentered{} \href{https://yieldformer-de.streamlit.app}{live dashboard}}\par}

\section{Introduction}
\label{sec:intro}

\IEEEPARstart{D}{istrict} yields of the main field crops matter to ministries, insurers and processors, but in Germany final state yields, to which most district yields are scaled, appear only in the year after harvest~\cite{destatisbee2026,destatis41241}. Machine learning has been applied to regional yield forecasting for a decade~\cite{vanklompenburg2020review,schauberger2020review,basso2019seasonal}, from tree ensembles and recurrent or convolutional networks~\cite{you2017deepgp,khaki2020cnnrnn,paudel2021mlforecasting} to transformers~\cite{lin2023mmstvit,srivastava2026cropfusionnet}. Three problems make published numbers hard to compare and easy to overrate.

\begin{figure}[!t]
	\centering
	\includegraphics[width=\linewidth]{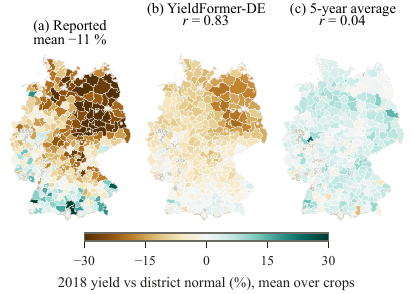}
	\caption{In the 2018 drought, \yf{} shows where yields fell (correlation over districts $r = 0.83$); the 5-year average does not ($r = 0.04$). Mean over crops of each district's 2018 yield relative to its long-term normal: (a) reported, (b) \yf{}, trained on harvest years up to 2016, (c) 5-year average. \yf{} finds the pattern but not the full depth ($-7$ against $-11$\,\% on average). Grey: no 2018 yield. 2018 was a development year (Section~\ref{sec:baselines}).}
	\label{fig:teaser}
\end{figure}

\textit{The normal dominates absolute scores.} On our test rows, an estimate that only knows each district's long-term normal reaches a pooled $R^2$ of 0.961 over ten crops and 0.17 to 0.49 within a crop. What a model must predict is the deviation from that normal, which is largely shared by many districts in the same year and driven by events such as the 2018 drought~\cite{beillouin2020europe2018,toreti2019seesaw} (Fig.~\ref{fig:teaser}).

\textit{Few independent seasons.} With MODIS from 2000 a model sees about 20 seasons, and our 16 test years carry about as much information as 10 to 14 equally informative ones. Tests on one to three years, as in two German deep-learning studies and a forecast system built on the second~\cite{srivastava2022cnn,srivastava2026cropfusionnet,agroforecastde}, can only separate large differences (Section~\ref{sec:disc:measure}). Machine learning with small data has shown limited gains for grain forecasting in North Africa~\cite{meroni2021small} and mixed gains over operational forecasts in Europe~\cite{paudel2021mlforecasting}.

\textit{Leakage through shared years.} When test districts share years with training districts, a model can learn the year's weather from the training rows~\cite{kapoor2023leakage,roberts2017crossvalidation,meyer2018ffs}; for German districts, skill drops sharply on unseen years~\cite{baatz2025generalization}, as it does elsewhere~\cite{morales2023past}.

We address these problems with a benchmark rather than a new architecture. Its question follows the title: do daily multivariate series of weather, soil water, satellite indices and crop stages let transformers for time series~\cite{liu2024itransformer,lim2021tft,nie2023patchtst} estimate German district yields of all major field crops in unseen years better than simple and classical references? Our contributions are:
\begin{enumerate}
	\item \textbf{A public dataset} for ten field crops in 367 German districts, 2000--2025: 69,418 official yields matched by district code, daily station weather with ERA5-Land gap filling, three soil-water layers, MODIS indices over arable land, six observed crop stages, soil and terrain, with a datasheet (Section~\ref{sec:data}, Appendix~\ref{app:datasheet}).
	\item \textbf{A benchmark protocol}: fixed rolling folds for 2010--2025, a season-end and an in-season task, metrics that measure skill against the district normal, uncertainty over whole years, and an evaluator that reproduces the leaderboard from stored predictions (Section~\ref{sec:bench}).
	\item \textbf{Baselines and a leaderboard}: simple references, gradient boosting, ridge regression, an LSTM and three transformers; their ensemble with a district error memory, \yf{}, is a leading candidate, level with its TFT member and only competitive with the classical references (Sections~\ref{sec:baselines}--\ref{sec:results}).
	\item \textbf{Evaluation lessons and a documented record}: where the skill lies, how measures and splits inflate it, re-runs of two published German studies and one operational system on their own splits, 27 pre-planned tests of which three passed, and forecasts for 2026--2028 frozen with SHA-256 hashes (Sections~\ref{sec:results}--\ref{sec:disc}).
\end{enumerate}

\section{Related Work}
\label{sec:related}

\textit{Yield models for Germany and Europe.} Statistical work explains German yields from weather~\cite{gornott2016regression,conradt2022absolut}, soil moisture~\cite{peichl2018maize,peichl2021damage}, the drivers of failures~\cite{webber2020yieldfailure} and the timing of heat and drought~\cite{luttger2018wheat,riedesel2023wheat,webber2018diverging}; Lischeid et al.~\cite{lischeid2022germany} applied machine learning to 351 counties and argued that it is ``no surrogate for science'', and Kern et al.~\cite{kern2018central} added MODIS for Central Europe. These studies mostly explain past yields rather than test forecasts on unseen years. The EU's JRC MARS system issues national forecasts whose accuracy~\cite{vandervelde2019mars}, behaviour in extremes~\cite{vandervelde2018wheat} and indicators~\cite{lecerf2019europe} have been assessed; Paudel et al.\ built machine-learning baselines on its inputs~\cite{paudel2021mlforecasting,paudel2022ml,paudel2023interpret}, and Meroni et al.~\cite{meroni2021small} found the gains over simple benchmarks often small with little data. Reviews cover approaches and data~\cite{schauberger2020review,basso2019seasonal,weiss2020meta}.

\textit{Deep learning for yield.} Deep models range from satellite histograms in a deep Gaussian process~\cite{you2017deepgp,wang2018transfer} to fully connected, CNN-RNN, CNN-LSTM, LSTM and graph-recurrent models for US counties~\cite{khaki2019dnn,khaki2020cnnrnn,sun2019cnnlstm,gavahi2021deepyield,jiang2020corn,fan2022gnnrnn}, where tree ensembles are often strong competitors~\cite{kang2020maize,shahhosseini2021coupling}, with similar comparisons elsewhere~\cite{cai2019wheat,kamir2020wheat,wolanin2020india,schwalbert2020soybean,cao2021rice} and Bayesian uncertainty~\cite{ma2021bnn}. Transformers entered with MMST-ViT for four US crops~\cite{lin2023mmstvit}, its CropNet dataset~\cite{lin2024cropnet}, a 70-crop California benchmark~\cite{kamangir2025california} and satellite transformers~\cite{gong2025tasit}. For Germany, a CNN for winter wheat~\cite{srivastava2022cnn}, the TFT-inspired CropFusionNet for three crops~\cite{srivastava2026cropfusionnet} and the operational AgroForecast-DE built on it~\cite{agroforecastde} publish enough detail to repeat their tests; Baatz~\cite{baatz2025generalization} found that tree and recurrent models lose much of their skill on unseen years. Appendix Table~\ref{tab:rw} compares the closest studies.

\textit{Time-series transformers, benchmarks and evaluation.} After Informer~\cite{zhou2021informer} and the finding that a linear model matched such transformers on long-horizon benchmarks~\cite{zeng2023dlinear}, newer designs change what a token is: a variable (iTransformer~\cite{liu2024itransformer}), a patch (PatchTST~\cite{nie2023patchtst}) or a time step with variable selection (TFT~\cite{lim2021tft}). On small tabular data tree ensembles remain hard to beat~\cite{grinsztajn2022tree}. CY-Bench~\cite{kallenberg2026cybench} harmonises sub-national maize and wheat yields for many countries and Duden et al.~\cite{duden2024germanyields} German yields and areas without predictors; to our knowledge no public dataset combines daily station weather, soil water, arable-land satellite indices and observed crop stages for all major field crops of a European country at district level. Our protocol follows standard practice for forecast evaluation: time-ordered tests~\cite{tashman2000outofsample}, splits along the structure to generalise over~\cite{roberts2017crossvalidation,ploton2020spatial}, skill against a reference~\cite{murphy1988skill} with consistent~\cite{gneiting2011pointforecasts} and proper interval scores~\cite{gneiting2007scoring}, resampling of whole years~\cite{efron1993bootstrap,kunsch1989bootstrap,cameron2008clustered} and plans written in advance~\cite{nosek2018prereg}.

\section{Dataset}
\label{sec:data}

\begin{table*}[t]
	\centering
	\footnotesize
	\caption{Joined sources. DWD: Deutscher Wetterdienst; CDC: Climate Data Center. All sources are public (licences in Appendix~\ref{app:datasheet}).}
	\label{tab:sources}
	\setlength{\tabcolsep}{4pt}
	\begin{tabular}{@{}L{3.5cm}L{6.9cm}L{3.0cm}L{3.3cm}@{}}
		\toprule
		Source & Variables used & Native unit, step & Aggregation to district-day \\
		\midrule
		Destatis 41241-01-03-4~\cite{destatis41241} & yields of 10 crops (dt/ha) & district, year & matched by district code \\
		DWD CDC stations~\cite{dwdcdc} & maximum and minimum temperature, precipitation, relative humidity & station, day & mean of stations in district \\
		ERA5-Land~\cite{munozsabater2021era5land} & soil water (3 layers), root-zone 7-day mean, solar radiation, vapour pressure deficit, potential evaporation, soil temperature, snow depth, wind; fills station gaps & \ang{0.1} grid, hourly & daily district mean; weather and wind over arable land \\
		MODIS MOD13Q1~\cite{didan2021mod13q1} & NDVI, EVI & \SI{250}{\meter}, 16 days & mean over arable land \\
		MODIS MOD15A2H~\cite{myneni2021mod15a2h} & leaf area index (LAI), fraction of absorbed photosynthetically active radiation (fPAR) & \SI{500}{\meter}, 8 days & mean over arable land \\
		CORINE Land Cover 2018~\cite{corine2018} & class 211, non-irrigated arable land (mask) & \SI{100}{\meter}, static & one mask for all years \\
		DWD phenology~\cite{kaspar2014phenology} & 6 development stages per crop & station, year & median of stations \\
		SoilGrids 2.0~\cite{poggio2021soilgrids} & sand, clay, organic carbon, pH, bulk density & \SI{250}{\meter}, static & value at district centroid \\
		Copernicus DEM~\cite{copdem2021} & elevation and slope statistics, aspect & \SI{90}{\meter}, static & district statistics \\
		\midrule
		\multicolumn{4}{@{}l@{}}{367 districts $\times$ 9,497 days (1 Jan 2000 to 31 Dec 2025); 69 daily and 23 static inputs; 69,418 district-crop-years with a reported yield.} \\
		\bottomrule
	\end{tabular}
\end{table*}

\begin{figure*}[t]
	\centering
	\includegraphics[width=\textwidth]{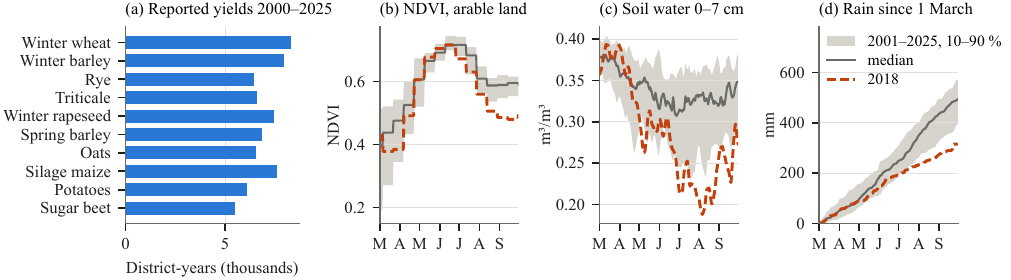}
	\caption{The unified dataset shows the 2018 drought in canopy, soil water and rain. (a) District-years with a reported yield per crop. (b)--(d) National means, 1 March to 30 September: NDVI over arable land, ERA5-Land top-layer soil water (7-day mean), cumulative precipitation. Grey band and solid line: 10--90\,\% range and median of 2001 (first full MODIS year) to 2025 without 2018; dashed: the drought year 2018.}
	\label{fig:dataset}
\end{figure*}

\begin{figure*}[t]
	\centering
	\includegraphics[width=\textwidth]{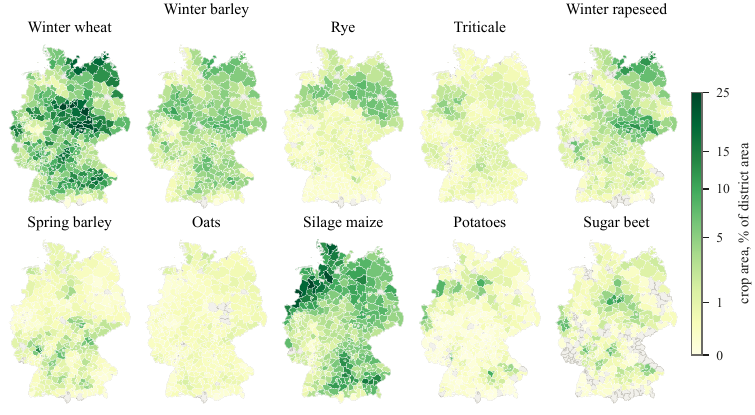}
	\caption{The ten crops are grown in different regions, so one model serves a different set of districts for each crop. Crop area as a share of district area, latest agricultural census from 2016 on (mostly 2020); grey: no value reported.}
	\label{fig:croparea}
\end{figure*}

The sources differ in spatial unit, time step and district boundaries, which changed in reforms between 2007 and 2016; we bring them onto one grid of district (NUTS-3, 2021 version~\cite{gisco_nuts2021}) and day (Table~\ref{tab:sources}, Fig.~\ref{fig:dataset}). Appendix~\ref{app:datasheet} gives a datasheet~\cite{gebru2021datasheets} and Appendix~\ref{app:inputs} all inputs.

\textit{Yields.} Destatis table 41241-01-03-4~\cite{destatis41241} gives yields in dt/ha, matched to districts by official district code with the successor table for the reforms; an earlier name-based matching had mixed up 18 city and rural districts of the same name. The panel has 367 of the 401 NUTS-3 districts (the other 34, all district-free cities or city states, report no yield) and 69,418 district-crop-years in 2000--2025; 363 districts have yields in the test years 2010--2025. Coverage ranges from 58\,\% (sugar beet) to 87\,\% (winter wheat) of the district-years (Appendix Table~\ref{tab:crops_data}) and follows where each crop is grown (Fig.~\ref{fig:croparea}). A series enters training only if it has yields in at least $\max(5, 0.6\,n)$ of the $n$ training years; test rows are never filtered. A label check flags 29 implausible official values (20 in test rows); they stay in the data and change no ranking. The test rows fall from 3,106 in 2010 to 1,821 in 2025, mostly in one step from 2015 to 2016 ($-637$), almost all of it in Bavaria, Hesse, Lower Saxony and North Rhine-Westphalia. We do not know the reason. Up to 2015 nearly every crop has a value in every Bavarian district, and 12 to 21\,\% of these values repeat another district's value of the same crop and year (3 to 10\,\% from 2016), so some early values may be regional estimates. The results hold on a balanced panel (Appendix~\ref{app:more}).

\textit{Weather and soil water.} Daily temperature, precipitation and humidity are station means~\cite{dwdcdc}, with ERA5-Land~\cite{munozsabater2021era5land,hersbach2020era5} over arable land filling 25\,\% of temperature and 23\,\% of precipitation district-days (60 districts have no station); ERA5-Land everywhere made estimates worse (daily precipitation $r = 0.686$ against stations). ERA5-Land also gives three soil-water layers, radiation, vapour pressure deficit (VPD), potential evaporation and climatic water balance; daily indicators mark heavy rain, bare frost, hot-dry days and wet soil. SoilGrids is read at the district centroid; 86 districts have median-filled values.

\textit{Remote sensing and crop stages.} MODIS NDVI, EVI, LAI and fPAR~\cite{didan2021mod13q1,myneni2021mod15a2h} are averaged over non-irrigated arable land (CORINE 2018~\cite{corine2018}) in Google Earth Engine~\cite{gorelick2017gee}; each composite enters on the last day of its period, with age flags. Six observed crop stages per crop from the DWD phenology network~\cite{kaspar2014phenology} enter as daily step inputs with running weather totals since sowing and over grain filling; observed ripeness and harvest dates carry outcome information, which defines the season-end task. District-month anomalies and static soil and terrain data~\cite{poggio2021soilgrids,copdem2021} complete the 69 daily and 23 static inputs.

\textit{Samples and leakage policy.} A sample is a district, crop and harvest year; its window runs from a national sowing date to a harvest date (winter wheat 7 October to 8 August) and is resampled to 220 steps. A data configuration excludes inputs only known after the season (full-season NDVI summaries) and mostly missing ones; normals, scaling and anomaly means are fitted per fold on training years, and only two choices are fixed for all folds: the CORINE 2018 mask and the wet-soil threshold (each district's 90th percentile of top-layer soil water in 2003--2015). Neither uses yields, but in the early folds both use information from after the test year; we did not test how much this matters.
\label{sec:data:leak}

\section{Benchmark}
\label{sec:bench}

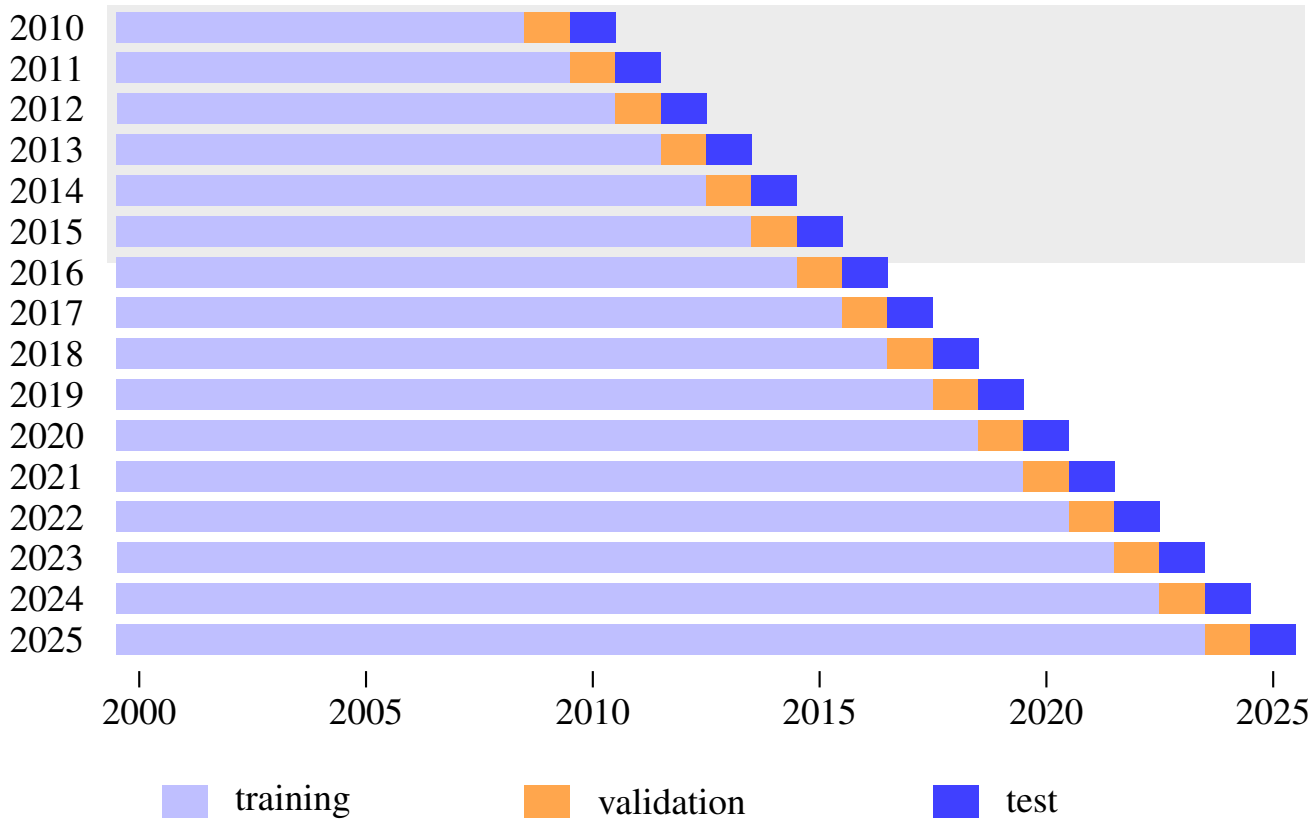
\begin{figure}[!tp]
	\centering
	\begin{tikzpicture}[x=0.30cm, y=0.27cm]
		\fill[gray!15] (-0.2, 9.6) rectangle (26.2, 15.9);
		\foreach \i in {0,...,15} {
			\pgfmathtruncatemacro{\Y}{2025-\i}
			\pgfmathsetmacro{\row}{\i}
			\pgfmathsetmacro{\tr}{\Y-2-2000+1}
			\fill[blue!25] (0, \row) rectangle (\tr, \row+0.75);
			\fill[orange!70] (\tr, \row) rectangle (\tr+1, \row+0.75);
			\fill[blue!75] (\tr+1, \row) rectangle (\tr+2, \row+0.75);
			\node[anchor=east, font=\scriptsize] at (-0.3, \row+0.37) {\Y};
		}
		\foreach \x/\l in {0/2000, 5/2005, 10/2010, 15/2015, 20/2020, 25/2025} {
			\draw (\x+0.5, -0.4) -- (\x+0.5, -0.8);
			\node[font=\scriptsize] at (\x+0.5, -1.4) {\l};
		}
		\fill[blue!25] (1, -4.0) rectangle (2, -3.2); \node[anchor=west, font=\scriptsize] at (2.2, -3.6) {training};
		\fill[orange!70] (9, -4.0) rectangle (10, -3.2); \node[anchor=west, font=\scriptsize] at (10.2, -3.6) {validation};
		\fill[blue!75] (18, -4.0) rectangle (19, -3.2); \node[anchor=west, font=\scriptsize] at (19.2, -3.6) {test};
	\end{tikzpicture}
	\caption{Rolling folds (one row per test year, 2010 at the top). Shaded: the decision window 2010--2015 used for every model decision from v7 on.}
	\label{fig:folds}
\end{figure}

\textit{Folds.} One fold per test year $Y = 2010, \ldots, 2025$: training on harvest years up to $Y-2$, validation on $Y-1$, test on $Y$ (Appendix Fig.~\ref{fig:folds}); a method may also use official yields of $Y-1$, which are published during year $Y$. This gives 37,383 test rows (17,718 in 2010--2015, 19,665 in 2016--2025). The \emph{primary window is 2016--2025}. The years 2010--2015 were the design-decision window of the reference models (Section~\ref{sec:baselines}) and are reported separately.

\textit{Tasks.} \textbf{T1, season end}: inputs up to the end of the crop's season window, including observed stages. \textbf{T2, in season}: inputs only up to 30 June or 31 July of the harvest year, later days set to missing and flagged as at prediction time.

\textit{Metrics.} For rows $\mathcal R$ with reported yields $y_i$ and estimates $\hat y_i$, $\mathrm{MAPE} = \frac{100}{|\mathcal R|}\sum_i |\hat y_i - y_i|/y_i$~\cite{hyndman2006accuracy} and accuracy $= 100 - \mathrm{MAPE}$, with differences in percentage points (pp). Skill against the long-term normal $y^{\mathrm{hist}}$ (Eq.~\ref{eq:normal}) on crop $c$ is
\begin{equation}
	S_c = 1 - \frac{\sum_{i\in\mathcal R_c}(\hat y_i - y_i)^2}{\sum_{i\in\mathcal R_c}(y^{\mathrm{hist}}_i - y_i)^2},
	\label{eq:skill}
\end{equation}
and the \emph{macro skill} averages $S_c$ over the ten crops~\cite{murphy1988skill}; the \emph{MAE skill} uses absolute instead of squared errors. We also report the share within $\pm10\,\%$ and \emph{national} accuracy on the plain district mean per crop and year. Ranges are scored by the interval score~\cite{gneiting2007scoring} and pinball loss.

\textit{Uncertainty and tests.} Districts in a year share weather, so we resample whole test years (10,000 draws, seed 0)~\cite{efron1993bootstrap,cameron2008clustered} and give 90\,\% percentile intervals in brackets and $P$, the share of resamples favouring the first estimate ($P_S$ for macro skill; not a $p$-value). As a second test we use an exact sign-flip randomisation over years: the per-year accuracy differences are randomly sign-flipped in all $2^n$ combinations, and the one-sided $p$ is the share of row-weighted means at least as large as the observed one.

\textit{Evaluator.} The script \nolinkurl{analysis/benchmark/evaluate.py} scores a prediction file with columns year, crop, landkreis (NUTS-3 code) and prediction on the fixed rows and reproduces the leaderboard (Table~\ref{tab:leaderboard}) from the stored predictions; its tests check the published numbers. It is included, with all analysis scripts, in the arXiv ancillary files (\texttt{anc/analysis/}). Fig.~\ref{fig:usage} lists the steps for a new method.

\begin{figure}[t]
	\centering
	\fbox{\begin{minipage}{0.94\linewidth}\footnotesize
		\textbf{1. Data.} District-crop-day table and official yields from the Hugging Face dataset (Section~\ref{sec:repro}).\\[1pt]
		\textbf{2. Train.} For test year $Y$, train on harvest years $\le Y{-}2$ and validate on $Y{-}1$; official yields of $Y{-}1$ may be used for corrections.\\[1pt]
		\textbf{3. Predict.} One csv or parquet file with columns \texttt{year}, \texttt{crop}, \texttt{landkreis} (NUTS-3 code) and \texttt{prediction} (dt/ha) for 2010--2025.\\[1pt]
		\textbf{4. Score.} \texttt{python evaluate.py --pred file --col prediction} gives every column of Table~\ref{tab:leaderboard} on the fixed 37,383 rows.\\[1pt]
		\textbf{5. Report.} Primary window 2016--2025 with whole-year intervals; new results can be added by a pull request with the prediction file.
	\end{minipage}}
	\caption{Five steps to put a new method on the leaderboard.}
	\label{fig:usage}
\end{figure}

\section{Baselines}
\label{sec:baselines}

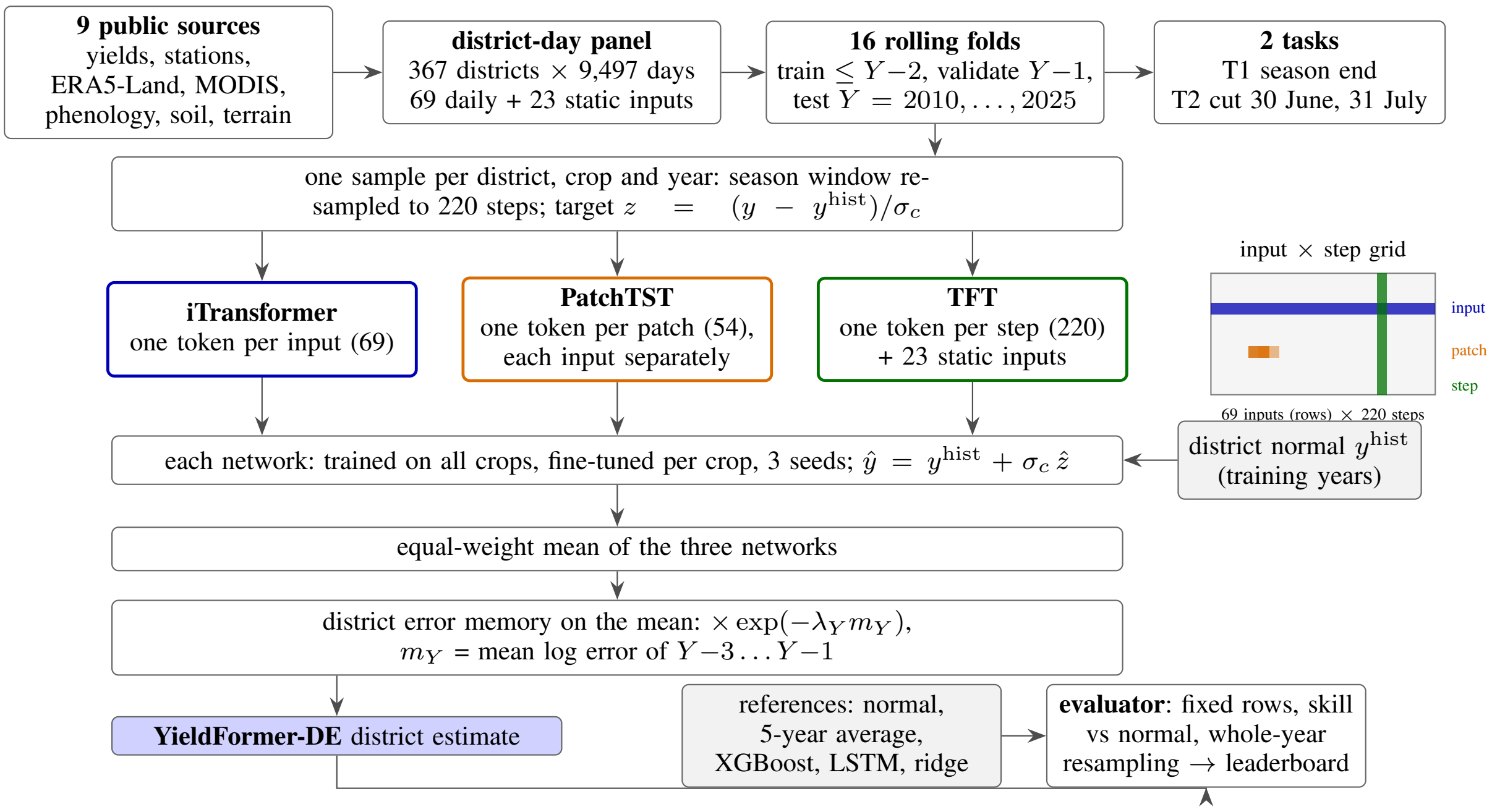
\begin{figure*}[t]
	\centering
	\begin{tikzpicture}[
		box/.style={draw=black!60, rounded corners=2pt, align=center, font=\footnotesize, inner sep=3pt, fill=white},
		net/.style={box, line width=0.9pt, minimum width=3.3cm, minimum height=1.0cm},
		arr/.style={-{Stealth[length=2mm]}, black!70}, x=1cm, y=1cm]
		\colorlet{cI}{blue!70!black}\colorlet{cP}{orange!85!black}\colorlet{cT}{green!45!black}
		\node[box, text width=3.3cm] (src) at (-6.0, 0) {\textbf{9 public sources}\\ yields, stations, ERA5-Land, MODIS, phenology, soil, terrain};
		\node[box, text width=3.4cm] (panel) at (-1.9, 0) {\textbf{district-day panel}\\ 367 districts $\times$ 9,497 days\\ 69 daily + 23 static inputs};
		\node[box, text width=3.4cm] (folds) at (2.2, 0) {\textbf{16 rolling folds}\\ train $\leq Y{-}2$, validate $Y{-}1$,\\ test $Y = 2010, \ldots, 2025$};
		\node[box, text width=2.9cm] (tasks) at (6.1, 0) {\textbf{2 tasks}\\ T1 season end\\ T2 cut 30 June, 31 July};
		\draw[arr] (src) -- (panel); \draw[arr] (panel) -- (folds); \draw[arr] (folds) -- (tasks);
		\node[box, text width=10.6cm] (resample) at (-1.2, -1.3) {one sample per district, crop and year: season window resampled to 220 steps; target $z=(y-y^{\mathrm{hist}})/\sigma_c$};
		\draw[arr] (folds.south) -- (folds.south |- resample.north);
		\node[net, draw=cI] (it) at (-5.0, -2.75) {\textbf{iTransformer}\\ one token per input (69)};
		\node[net, draw=cP] (pt) at (-1.2, -2.75) {\textbf{PatchTST}\\ one token per patch (54),\\ each input separately};
		\node[net, draw=cT] (tft) at (2.6, -2.75) {\textbf{TFT}\\ one token per step (220)\\ + 23 static inputs};
		\draw[arr] (resample.south -| it.north) -- (it.north);
		\draw[arr] (resample.south -| pt.north) -- (pt.north);
		\draw[arr] (resample.south -| tft.north) -- (tft.north);
		\begin{scope}[shift={(5.15, -3.45)}]
			\fill[gray!8] (0, 0) rectangle (2.4, 1.3); \draw[black!50] (0, 0) rectangle (2.4, 1.3);
			\fill[cI, opacity=0.75] (0, 0.86) rectangle (2.4, 0.98);
			\fill[cP, opacity=0.85] (0.40, 0.40) rectangle (0.62, 0.52); \fill[cP, opacity=0.45] (0.51, 0.40) rectangle (0.73, 0.52);
			\fill[cT, opacity=0.75] (1.78, 0) rectangle (1.88, 1.3);
			\node[font=\scriptsize, anchor=south] at (1.2, 1.3) {input $\times$ step grid};
			\node[font=\tiny, anchor=north, align=center] at (1.2, -0.02) {69 inputs (rows) $\times$ 220 steps};
			\node[font=\tiny, text=cI, anchor=west] at (2.45, 0.92) {input};
			\node[font=\tiny, text=cP, anchor=west] at (2.45, 0.46) {patch};
			\node[font=\tiny, text=cT, anchor=west] at (2.45, 0.08) {step};
		\end{scope}
		\node[box, text width=10.6cm] (conv) at (-1.2, -4.15) {each network: trained on all crops, fine-tuned per crop, 3 seeds; $\hat y = y^{\mathrm{hist}} + \sigma_c\, \hat z$};
		\node[box, minimum width=2.6cm, fill=gray!10] (hist) at (6.1, -4.15) {district normal $y^{\mathrm{hist}}$\\ (training years)};
		\draw[arr] (it.south) -- (it.south |- conv.north);
		\draw[arr] (pt.south) -- (pt.south |- conv.north);
		\draw[arr] (tft.south) -- (tft.south |- conv.north);
		\draw[arr] (hist) -- (conv);
		\node[box, text width=10.6cm] (mean) at (-1.2, -5.1) {equal-weight mean of the three networks};
		\node[box, text width=10.6cm] (mem) at (-1.2, -6.05) {district error memory on the mean: $\times \exp(-\lambda_Y m_Y)$, $m_Y$ = mean log error of $Y{-}3 \ldots Y{-}1$};
		\node[box, text width=4.6cm, fill=blue!18] (out) at (-4.2, -7.1) {\textbf{\yf{}} district estimate};
		\node[box, text width=3.2cm, fill=gray!10] (refs) at (1.2, -7.1) {references: normal, 5-year average, XGBoost, LSTM, ridge};
		\node[box, text width=3.2cm] (eval) at (5.1, -7.1) {\textbf{evaluator}: fixed rows, skill vs normal, whole-year resampling $\rightarrow$ leaderboard};
		\draw[arr] (conv) -- (mean); \draw[arr] (mean) -- (mem); \draw[arr] (mem.south -| out.north) -- (out.north);
		\draw[arr] (refs) -- (eval);
		\draw[arr] (out.south) -- ++(0, -0.35) -| (eval.south);
	\end{tikzpicture}
	\caption{The benchmark and its main baseline. Top: data, folds and tasks shared by every method. Middle: the three networks of \yf{} make different tokens from the same input grid (inset). Bottom: the ensemble, its error memory and the evaluator that scores every estimate on the same rows. The district normal, all scaling and the memory factor are fitted on years before the test year.}
	\label{fig:overview}
\end{figure*}

\textit{References.} The \emph{long-term normal} of district $d$ and crop $c$, fitted on the training years $\mathcal T$, is
\begin{equation}
	y^{\mathrm{hist}}_{dc}(t) = \bar y_{dc} + b_c\,(t - \bar t_{dc}),
	\label{eq:normal}
\end{equation}
with the district's mean training yield $\bar y_{dc}$ and mean training year $\bar t_{dc}$; the crop trend $b_c$ is fitted on yearly mean residuals and kept only if $p < 0.01$ and large enough to matter. The \emph{5-year average} is the mean yield of $Y-5$ to $Y-1$ (else $y^{\mathrm{hist}}$). \emph{XGBoost}~\cite{chen2016xgboost} uses each daily input averaged over eight parts of the season plus static inputs and crop code, with settings fixed in advance and never tuned. \emph{Ridge regression} uses the same features under guards frozen in a written plan (constant features dropped, standardised values clipped to $\pm5$, penalty chosen on the validation year), pooled over crops or per crop (Appendix~\ref{app:ridge}). The \emph{LSTM}~\cite{hochreiter1997lstm} is a sequence reference without attention: two layers of 128 units read the same $69 \times 220$ input, and the last step gives the estimate. It shares the loss, folds, seeds, early stopping, per-crop fine-tuning and memory of the transformers below. Its settings were fixed before its only run and never tuned; it was run after \yf{} was final and informed no decision. All are shown with and without the error memory below.

\textit{Transformers.} Three existing architectures predict the standardised deviation $z = (y - y^{\mathrm{hist}})/\sigma_c$ from the 220-step series (Fig.~\ref{fig:overview}). We chose them because they make different tokens from the same $69 \times 220$ input: the iTransformer~\cite{liu2024itransformer} one per input (69 tokens), PatchTST~\cite{nie2023patchtst} one per patch of 8 steps with stride 4 (54 patches), encoding each input separately, and the TFT~\cite{lim2021tft} one per time step after weighting the inputs. Our versions differ from the originals where one value per sample is predicted instead of a horizon. The iTransformer and PatchTST flatten all token outputs into one linear head; for PatchTST this head, about 0.48\,M of 1.27\,M parameters, is the only place where inputs mix. Neither uses reversible instance normalisation, since inputs are scaled per fold. The TFT, implemented by us, uses linear input embeddings, an LSTM~\cite{hochreiter1997lstm} encoder without decoder, the last step as the single attention query, MSE instead of quantile loss, and the 23 static inputs without the district number. The iTransformer and PatchTST see no static input, so they learn crop differences only through per-crop fine-tuning. Each network is trained on all crops (MSE of $z$, AdamW~\cite{loshchilov2019adamw}, early stopping on the validation year), fine-tuned per crop on the training years, with the variant chosen on the validation year, and averaged over three seeds; there was no hyperparameter search (Appendix Table~\ref{tab:hyper}).

\textit{Error memory and \yf{}.} A district's error persists because the normal lags shifts in its level. With $p_{dct}$ the rolling estimate of an earlier year $t$ and $m_{dcY}$ the mean of $\ln(p_{dct}/y_{dct})$ over $t = Y{-}3, \ldots, Y{-}1$, the corrected estimate is $p_{dcY}\exp(-\lambda_Y m_{dcY})$, with one $\lambda_Y \in \{0, 0.05, \ldots, 1\}$ chosen by MAPE on earlier test years from 2011 on (0 to 0.35). Until two such years exist (2010--2012), $\lambda_Y = 0$; without an earlier error, $m = 0$. All estimates are positive, so the logarithm is defined. \yf{} averages the three networks with equal weights and then applies the memory to the average (Algorithm~\ref{alg:yf} in the appendix); the weights were fixed before the PatchTST results were known.

\textit{Development record.} The networks were developed in 20 versions, each with a written, dated plan~\cite{nosek2018prereg}. From version 7 on, a change was kept only if, on the design-decision window 2010--2015, macro skill rose with $P_S \ge 0.95$, MAPE fell and no crop got worse in all six years. Of 27 tests, three passed: MODIS over arable land, the error memory ($P_S = 0.984$) and the ensemble ($P_S = 0.967$); the last two do not reach the Bonferroni level for 14 decisions. The rule is a heuristic for choosing models, not a formal test that controls the error rate. 2016--2025 shaped the first five versions, so neither window is clean (Appendix~\ref{app:versions}).

\section{Results}
\label{sec:results}

\subsection{Leaderboard: season-end task}
\label{sec:res:main}

\begin{table*}[t]
	\centering
	\footnotesize
	\caption{The transformer ensemble and its TFT member lead the candidates, but XGBoost with memory is level in the primary window. Leaderboard on the fixed rolling folds (37,383 district-crop-years; 19,665 in the primary window 2016--2025). Acc.: accuracy, 100 $-$ MAPE (\%); skill: macro MSE skill against the long-term normal (Eq.~\ref{eq:skill}); MAE skill likewise with absolute errors; $\pm$10\,\%: share within 10\,\% of the reported yield; Nat.: accuracy of the plain district mean per crop and year. 2010--2015 is the design-decision window of the candidates. Bold: highest among the candidates (upper block); the lower blocks are references. Season end unless stated. In-season rows from the stored horizon predictions.}
	\label{tab:leaderboard}
	\setlength{\tabcolsep}{4.5pt}
	\begin{tabular}{@{}lrrrrrrr@{}}
		\toprule
		& \multicolumn{5}{c}{Primary window 2016--2025} & 2010--15 & 2010--25 \\
		\cmidrule(lr){2-6}
		Estimate & Acc. & Skill & MAE skill & $\pm$10\,\% & Nat. & Acc. & Acc. \\
		\midrule
\yf{} (ensemble + memory) & 88.81 & 0.294 & 0.174 & 59.8 & 95.41 & \textbf{88.80} & 88.81 \\
\quad TFT + memory & \textbf{88.91} & \textbf{0.303} & \textbf{0.181} & \textbf{60.5} & \textbf{95.62} & 88.76 & \textbf{88.84} \\
\quad iTransformer + memory & 88.38 & 0.232 & 0.136 & 57.3 & 94.93 & 88.48 & 88.43 \\
\quad PatchTST + memory & 87.95 & 0.199 & 0.115 & 56.9 & 94.63 & 87.81 & 87.88 \\
\quad three networks, no memory & 88.31 & 0.242 & 0.142 & 58.5 & 95.57 & 88.67 & 88.48 \\
\midrule
XGBoost + memory & 88.60 & 0.275 & 0.166 & 60.1 & 95.16 & 87.60 & 88.12 \\
XGBoost & 87.95 & 0.209 & 0.126 & 58.1 & 95.38 & 87.47 & 87.72 \\
LSTM + memory & 88.19 & 0.230 & 0.129 & 57.3 & 94.62 & 87.82 & 88.01 \\
LSTM & 87.58 & 0.155 & 0.087 & 54.9 & 94.77 & 87.71 & 87.64 \\
Ridge per crop + memory & 88.43 & 0.231 & 0.137 & 58.2 & 95.09 & 87.82 & 88.14 \\
Ridge pooled + memory & 87.34 & 0.029 & 0.056 & 54.6 & 94.08 & 87.67 & 87.50 \\
Ridge pooled & 86.84 & $-0.027$ & 0.021 & 52.9 & 94.19 & 87.45 & 87.12 \\
5-year average + memory & 86.17 & $-0.016$ & $-0.001$ & 51.9 & 92.67 & 87.63 & 86.86 \\
Long-term normal + memory & 86.62 & 0.070 & 0.039 & 53.6 & 93.24 & 87.02 & 86.81 \\
5-year average & 86.19 & $-0.010$ & 0.003 & 52.1 & 92.76 & 87.65 & 86.88 \\
Long-term normal & 85.94 & 0.000 & 0.000 & 51.8 & 93.45 & 86.89 & 86.39 \\
		\midrule
		\multicolumn{8}{@{}l}{\textit{In-season task T2 (inputs cut at the issue date):}} \\
		\yf{}, 30 June & 87.09 & & & & 93.17 & 86.88 & 86.99 \\
		\yf{}, 31 July & 87.90 & & & & 94.34 & 88.14 & 88.01 \\
		Ensemble without MODIS, 30 June & 87.52 & & & & & 87.30 & 87.41 \\
		Ensemble without MODIS, 31 July & 88.09 & & & & & 88.17 & 88.13 \\
		\bottomrule
	\end{tabular}
\end{table*}

In 2016--2025 (Table~\ref{tab:leaderboard}), \yf{} gains +2.62\pp{} [1.08, 4.65] over the 5-year average and +2.87\pp{} [1.54, 4.33] over the normal, a MAPE of 11.2 against 13.8 and 14.1\,\% (19 and 20\,\% lower); it beats both references for all ten crops over 2010--2025 and the normal in every year (Appendix Fig.~\ref{fig:years}). Against the classical references it is only competitive: XGBoost with memory is level in 2016--2025 (+0.21\pp{} [$-0.07$, 0.50]), the per-crop ridge is 0.38\pp{} [0.03, 0.76] behind and the LSTM with memory 0.62\pp{} [0.12, 1.13]. The LSTM is level with the iTransformer and PatchTST in these years, so attention alone does not explain the lead. Over 2010--2025 \yf{} leads all three by 0.7 to 0.8\pp{}, but mostly in the design-decision window, where the networks were tuned through many versions and the references were not. A single TFT with memory is as accurate as the ensemble ($-0.04$\pp{} [$-0.30$, 0.21] over 2010--2025). We keep the ensemble for robustness, not accuracy: its worst crop-year trails the best of the four estimates by 9.5\pp{}, the members' by 14.6 to 17.1\pp. The memory adds 0.33\pp{} to the networks over 2010--2025. Test statistics, 95\,\% intervals and checks on a balanced panel and without single years are in Appendix~\ref{app:more}.

\subsection{Poor and good seasons}
\label{sec:res:seasons}

Poor crop-years (national yield at least 10\,\% below normal) are 8\,\% of the rows but carry 42.5\,\% of the gain over the 5-year average (Appendix Table~\ref{tab:seasons}): \yf{} cuts the district error there by 37\,\% and the national error by 60\,\%. This comes from learning how weather and canopy affect yield, not from the architecture: XGBoost without memory reaches 82\,\% of the gain and the pooled ridge with memory 82.2\,\% accuracy. The result rests on six seasons, and the reduction is 24\,\% in 2010--2015 against 41.5\,\% in 2016--2025. In good years the model captures only about a third of the upswing, and where a district yield falls 20\,\% or more below normal, the estimate is too high in 98.5\,\% of cases. Severe losses are therefore understated, which limits use for insurance.

\subsection{Where the skill lies}
\label{sec:res:swing}

\begin{figure*}[t]
	\centering
	\includegraphics[width=0.92\textwidth]{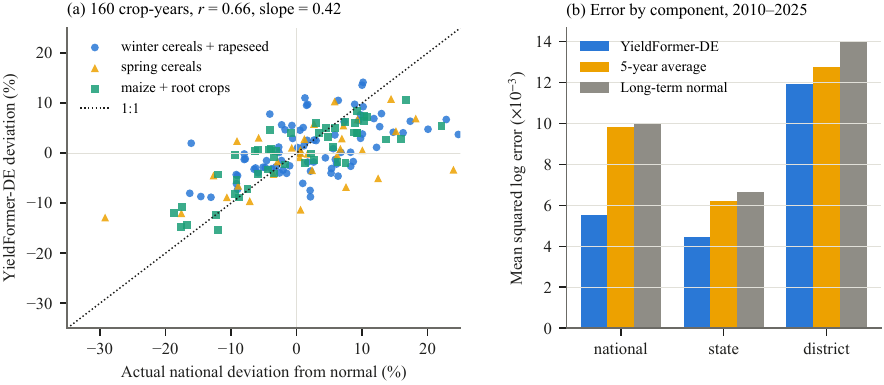}
	\caption{The model mainly estimates the national and regional swing of a year. (a) Predicted against actual national deviation from the long-term normal for the 160 crop-years (plain district means). The slope of predicted on actual is 0.42; the slope of actual on predicted is 1.04. (b) Squared log error split into a national part (mean error per crop and year), a state part (state mean minus national) and a district part (the rest).}
	\label{fig:swing}
\end{figure*}

\begin{figure*}[t]
	\centering
	\includegraphics[width=5.0in]{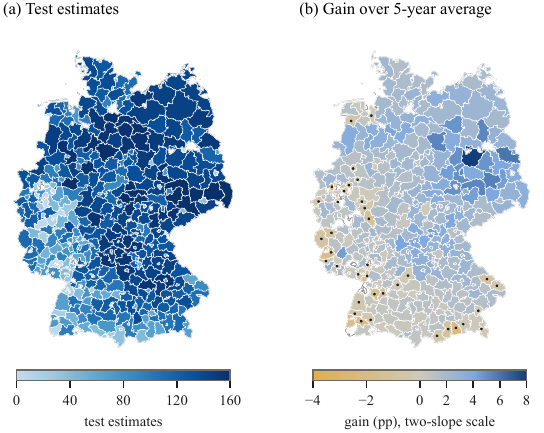}
	\caption{\yf{} beats the 5-year average in 309 of 345 districts, most clearly in the east. (a) Test estimates per district, 2010--2025, all crops. (b) Gain of \yf{} over the 5-year average (pp) for the 345 districts with at least 20 estimates; dot: \yf{} worse; white: no data or fewer estimates. The colour scale of (b) has two slopes: $-4$ to 0 and 0 to 8\pp{} take equal lengths.}
	\label{fig:map}
\end{figure*}

Splitting the squared log error into a national part (mean error of the crop and year), a state part and a district part, \yf{} removes 44\,\% of the national, 29\,\% of the state and only 6\,\% of the district error of the 5-year average (Fig.~\ref{fig:swing}b); 77\,\% of its improvement over the normal lies in the national and state parts, so the model is mainly an estimator of the year's regional swing. The predicted national deviation correlates with the real one at $r = 0.66$ [0.52, 0.77]; it is calibrated (slope of real on predicted 1.04), and for a given real deviation it anticipates on average about 42\,\% (Fig.~\ref{fig:swing}a). The correlation is 0.83--0.86 for potatoes, silage maize and sugar beet but 0.42 for winter wheat and 0.39 for rapeseed, consistent with the weak weather signal for wheat in earlier German studies~\cite{conradt2022absolut,webber2020yieldfailure}. A proposed benchmark sub-task is therefore the district residual after the regional swing, where all current models gain little. Regionally, \yf{} beats the 5-year average in 309 of the 345 districts with at least 20 estimates, with larger gains in the eastern states, where yields vary more (Fig.~\ref{fig:map}; Appendix~\ref{app:more}).

\subsection{In-season task}
\label{sec:res:inseason}

\begin{figure*}[t]
	\centering
	\includegraphics[width=\textwidth]{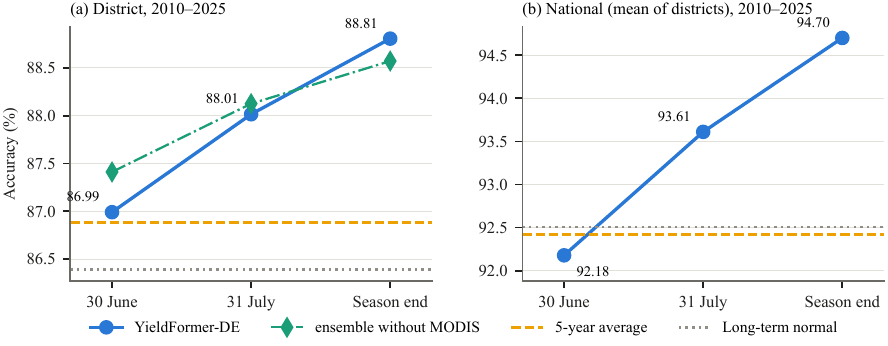}
	\caption{Most of the skill arrives late in the season. Accuracy 2010--2025 with inputs cut at 30 June and 31 July (later inputs set to missing and flagged, as at prediction time) and at season end. (a) District level, with the ensemble trained without MODIS inputs; (b) national level.}
	\label{fig:inseason}
\end{figure*}

With the members' inputs cut at 30 June or 31 July (Fig.~\ref{fig:inseason}; Table~\ref{tab:leaderboard}, lower block), \yf{} reaches 87.09 and 87.90\,\% in 2016--2025 against 86.19\,\% for the 5-year average, and 86.99 and 88.01\,\% over 2010--2025, where 30 June gives no gain (+0.11\pp{} [$-0.82$, 1.21]). The 30 June estimate is biased low by 2.7\,\%; by 31 July the bias is near zero and about 60\,\% of the season-end gain is recovered. These rows are not bounds: masked full-season models may understate models trained per issue date, while stage dates reported after the season and the previous year's official yields make the backtest better informed than a real-time forecast; a proper T2 baseline needs models trained per issue date. Without MODIS the ensemble is slightly better at 30 June (+0.42\pp{} [$-0.07$, 0.86]) and loses 0.23\pp{} [0.06, 0.41] at season end (Appendix Table~\ref{tab:inputs}); weather, soil water and stages carry most of what 250--500\,m pixels add, and on matched data Sentinel-2~\cite{drusch2012sentinel2} was more informative than MODIS~\cite{adriko2025modis}.

\subsection{Uncertainty of the issued ranges}

The 80\,\% ranges built from each estimate's past errors cover 78\,\% of the reported yields in 2019--2025 for \yf{} (Appendix Table~\ref{tab:intervals}) and are slightly too narrow, with misses mostly on the high side in good years. Their interval score is lower than that of the same ranges around the 5-year average or the normal, which are wider, and level with XGBoost and the TFT member. We do not claim calibrated uncertainty.

\subsection{Published German models on their own splits}
\label{sec:res:papers}

\begin{table*}[t]
	\centering
	\footnotesize
	\caption{The ensemble leads in five of eight study-crop-period cases on the published splits, but six of the 18 published scores do not beat a district average. Published German models and our three-network ensemble (no memory), retrained on each study's split and scored with its measure. Publ.: published score (CropFusionNet, Srivastava et al.) or published test predictions scored on the same rows (AgroForecast-DE, observed weather up to July or September). Avg.: long-term district average fitted on the same training years. Skill: $1 - e/e_{\mathrm{Avg}}$ with squared errors for $R^2$ and RMSE and absolute errors for MAPE and MAE; $\le 0$ means no better than Avg. YF roll.: rolling \yf{} on the same years (indicative only; it saw newer yields, and for AgroForecast-DE it covers 539 or 470 instead of 424 or 375 rows). Boxes mark the better of Publ.\ and Ours: green, ours; red, published. $^\dagger$Secondary view: CropFusionNet's public evaluation notebook reports validation, test and pooled 2019--2024 metrics and uses the pooled set for its model comparison~\cite{cropfusionnetcode}; which set the published $R^2$ refers to is not stated in the code. This view includes our validation years 2019--2021, and its Avg.\ is on our rows.}
	\label{tab:papers}
	\setlength{\tabcolsep}{4.5pt}\renewcommand{\arraystretch}{1.12}
	\begin{tabular}{@{}lllrlrrrrrr@{}}
		\toprule
		& & & & & & & & & \multicolumn{2}{c@{}}{Skill vs Avg.} \\
		\cmidrule(l){10-11}
		Study & Crop & Test years & Rows & Measure & Publ. & Ours & Avg. & YF roll. & Publ. & Ours \\
		\midrule
		AgroForecast-DE~\cite{agroforecastde} & Winter wheat & 2023--24 & 424 & $R^2$ & 0.183 & \ours{0.329} & 0.320 & 0.506 & $-0.20$ & 0.01 \\
		& & & & RMSE & 9.51 & \ours{8.62} & 8.68 & 7.65 & $-0.20$ & 0.01 \\
		& & & & MAPE (\%) & 12.06 & \ours{10.70} & 10.94 & 9.48 & $-0.10$ & 0.02 \\
		& Silage maize & 2023--24 & 375 & $R^2$ & 0.398 & \ours{0.491} & 0.382 & 0.505 & 0.03 & 0.18 \\
		& & & & RMSE & 56.60 & \ours{52.04} & 57.34 & 50.34 & 0.03 & 0.18 \\
		& & & & MAPE (\%) & 10.85 & \ours{9.66} & 10.78 & 9.22 & $-0.01$ & 0.10 \\
		\midrule
		CropFusionNet~\cite{srivastava2026cropfusionnet} & Winter wheat & 2022--24 & 818 & $R^2$ & \theirs{0.597} & 0.548 & 0.486 & 0.622 & 0.22 & 0.12 \\
		& & 2019--24$^\dagger$ & 1,652 & $R^2$ & 0.597 & \ours{0.599} & 0.514 & 0.636 & 0.17 & 0.17 \\
		& Silage maize & 2022--24 & 720 & $R^2$ & \theirs{0.752} & 0.640 & 0.210 & 0.695 & 0.69 & 0.54 \\
		& & 2019--24$^\dagger$ & 1,472 & $R^2$ & \theirs{0.752} & 0.699 & 0.345 & 0.725 & 0.62 & 0.54 \\
		& Winter barley & 2022--24 & 760 & $R^2$ & 0.445 & \ours{0.645} & 0.420 & 0.653 & 0.04 & 0.39 \\
		& & 2019--24$^\dagger$ & 1,543 & $R^2$ & 0.445 & \ours{0.604} & 0.421 & 0.601 & 0.04 & 0.32 \\
		\midrule
		Srivastava et al.~\cite{srivastava2022cnn} & Winter wheat & 2017 & 286 & RMSE & 6.60 & \ours{5.59} & 6.54 & 5.39 & $-0.02$ & 0.27 \\
		& & & & MAE & 5.20 & \ours{4.29} & 5.07 & 4.16 & $-0.03$ & 0.15 \\
		& & 2018 & 284 & RMSE & 8.40 & \ours{8.16} & 10.90 & 8.12 & 0.41 & 0.44 \\
		& & & & MAE & 7.10 & \ours{6.52} & 8.90 & 6.58 & 0.20 & 0.27 \\
		& & 2019 & 279 & RMSE & \theirs{6.40} & 7.02 & 7.42 & 6.54 & 0.26 & 0.10 \\
		& & & & MAE & \theirs{5.00} & 5.34 & 5.62 & 5.00 & 0.11 & 0.05 \\
		\bottomrule
	\end{tabular}
\end{table*}

Retrained on each study's split without memory (Table~\ref{tab:papers}), the ensemble is ahead in five of eight cases (study, crop and test period) and behind in three: CropFusionNet wheat and silage maize, and Srivastava et al.\ for 2019 (11 of 15 metric rows on the stated test years). AgroForecast-DE's published test predictions come from its training script with observed weather up to July for wheat and September for silage maize, not from seasonal weather forecasts~\cite{agroforecastde}, so these two cases compare like with like up to a few weeks of season; the wheat lead, however, is level with the district average (skill 0.01). CropFusionNet's public evaluation notebook also reports pooled 2019--2024 metrics~\cite{cropfusionnetcode}; on that view wheat would be level, but it includes our validation years, so we keep wheat as a loss. The silage maize loss holds for every one of our networks. The comparisons are not blind (2017--2024 were development years) and, with one to three test years, only indicative. They cover three crops; \yf{} is trained on ten (per-crop results in Table~\ref{tab:percrop}). Six of the 18 published scores do not beat the long-term district average fitted on the same years, so we report skill against it.

\textit{Operational check.} Against the JRC MARS forecasts for 2025~\cite{jrcmars2025aug,jrcmars2025sep}, area-weighted, the mean absolute error over nine crops is 6.1\,\% for \yf{} and 6.4\,\% for MARS; MARS is closer for cereals and rapeseed (5.6 against 8.3\,\%), \yf{} for maize and root crops, where our backtest had weather up to harvest. A 2026 forecast, frozen on 11 October 2026 after preliminary national yields but before district yields, has a national error of 5.5\,\% against 7.3\,\% for the frozen normal; it is not blind at national level, and the district-level test follows publication (Appendix~\ref{app:external}).

\section{Evaluation Lessons}
\label{sec:disc}
\label{sec:disc:measure}

\textit{Absolute $R^2$.} Pooled over crops, \yf{} reaches $R^2 = 0.976$ and the normal 0.961: pooled $R^2$ mostly measures how different districts and crops are. Within crops the means are 0.52 and 0.34; only skill against the normal isolates what a model adds.

\textit{Short tests.} From the yearly differences in macro skill between \yf{} and its strongest alternatives, the smallest difference a one-sided paired $t$-test detects with 80\,\% power is 0.13 to 0.24 for three test years and 0.31 to 0.56 for two, against a total skill of 0.275 for \yf{}: tests on one to three years separate only models that differ by about that much.

\textit{Counting wins.} Shrinking \yf{} toward the normal raises the crop-years in which it beats the normal from 133 to 148 of 160 while its macro skill falls from 0.275 to 0.047~\cite{gneiting2011pointforecasts}.

\textit{Non-temporal splits.} Borrowing the same-year yields of other districts in the state, without any trained model, gives 91.0\,\% accuracy and a macro skill of 0.49, far above any model that respects time (Appendix Table~\ref{tab:measure})~\cite{kapoor2023leakage,roberts2017crossvalidation,morales2023past}.

\textit{Model class.} Gradient boosting and a per-crop linear model on the same seasonal features come within about 0.4\pp{} of the transformers in 2016--2025, the untuned LSTM within 0.6\pp{} of \yf{}, and all learners capture most of the poor-season gain; on these inputs and this record length, the inputs and the protocol matter more than the architecture.

\section{Limitations}
\label{sec:limits}

\begin{enumerate}
	\item \textbf{No clean retrospective test.} Later design decisions used 2010--2015, earlier ones 2016--2025; the memory and the ensemble do not pass Bonferroni. Only the 2026 district-level score of the frozen forecast can be blind, provided that its hash (Table~\ref{tab:sha}) is public before the district yields are. The national check is not blind.
	\item \textbf{Few seasons.} The error behaves like about 14 equally informative seasons and its reduction like about 10 (about 6 per crop); 2018 carries a fifth of the reduction. Few year clusters make bootstrap intervals approximate~\cite{cameron2008clustered}.
	\item \textbf{Outcome information and in-season design.} Observed ripeness and harvest dates enter T1; T2 uses full-season models with masked inputs and stage dates reported after the season.
	\item \textbf{Baselines.} XGBoost and the LSTM had one untuned configuration each and ridge a single-year penalty choice (fragile in 2023); no tuned tree model, linear time-series model or foundation model was run, and the networks' only hyperparameter search was a small fine-tuning grid (Table~\ref{tab:hyper}). The LSTM stopped improving after one or two epochs in 16 of 48 runs, so a lower learning rate might help it. Per-seed predictions of the transformers were not stored, so their spread over seeds is unknown. Of the networks, only the TFT sees the static inputs, so differences between them are not due to architecture alone.
	\item \textbf{Scope.} One country, 250--500\,m MODIS, national season dates, no irrigation, disease, pest or management data; ``national'' is an unweighted district mean unless area-weighted.
	\item \textbf{Public record.} Plans and forecast hashes carry dates from the repository's version history, kept with Knot~\cite{knot2026}; an archive deposit with a DOI is planned.
\end{enumerate}

\section{Reproducibility and Data Availability}
\label{sec:repro}

{\raggedright Code, configurations, the 20 written plans, the rolling prediction tables and the frozen forecasts are at \url{https://github.com/roshangupta00750/transformer-based-crop-yield-prediction} (release v1.0.0 with SHA-256 checksums); trained networks at \url{https://huggingface.co/Roshangupta007/YieldFormer-DE}; the dataset (25.4 million district-crop-day rows, official yields, district codes and all backtest estimates) at \url{https://huggingface.co/datasets/Roshangupta007/YieldFormer-DE-data}. A live dashboard with the data, forecasts and comparisons is at \url{https://yieldformer-de.streamlit.app}. The evaluator, its tests, the leaderboard and the scripts behind every recomputed number are included in the arXiv ancillary files (\texttt{anc/analysis/}). The networks were trained with Python 3.13 and PyTorch 2.6. Code is MIT-licensed; source data keep their licences (Appendix~\ref{app:datasheet}). Project files, plans and analysis scripts were versioned with Knot~\cite{knot2026}, a version-control tool developed by the first author.\par}

\section{Conclusion}
\label{sec:concl}

We release a benchmark for German district yields: a public daily dataset for ten crops in 367 districts, a strict rolling protocol with fixed folds, season-end and in-season tasks, an evaluator and a leaderboard. On it, the transformer ensemble \yf{} is a leading candidate, level with its TFT member, lowering the 2016--2025 error from 13.8 to 11.2\,\% against the 5-year average, but gradient boosting is level in those years and a per-crop linear model and an LSTM are close, so the transformers are competitive rather than necessary. Most of the skill is the national and regional swing, it arrives late in the season, and it owes little to MODIS. The evaluation lessons, that pooled $R^2$, short tests, counts of wins and shared-year splits each overstate skill, may also hold for other regional benchmarks with few independent seasons. Natural next steps are tuned baselines on the fixed folds, models trained per issue date, more countries, and the district-level score of the frozen 2026 forecast, a prospective test if its hash is public before the district yields.

\bibliographystyle{IEEEtranN}
\bibliography{references}

\setcounter{dbltopnumber}{2}
\renewcommand{\dbltopfraction}{0.85}
\appendices

\section{Datasheet}
\label{app:datasheet}

Following Gebru et al.~\cite{gebru2021datasheets}.
\textit{Motivation.} Created to test district yield models on unseen years for all major German field crops; by the authors at the Computer Vision Lab, CAIDAS, JMU W\"urzburg.
\textit{Composition.} One row per district, crop and day for each of the 69,418 district-crop-years with a reported yield (25,356,273 rows, fewer than the full grid of 367 districts, ten crops and 9,497 days), 2000--2025, with 69 daily and 23 static inputs (Table~\ref{tab:inputs_all}) and the official yield. The released official-yield table also contains values for 1999, which no model uses. Missing yields are withheld by Destatis when few farms grow a crop; 25\,\% of temperature and 23\,\% of precipitation district-days are ERA5-Land gap fills, flagged per value. 29 implausible official yields are flagged but kept. No personal data.
\textit{Collection and preprocessing.} Public sources (Table~\ref{tab:sources}), accessed in 2026; matched by official district code. After a reform the value under the current code is used; a year without one is filled only if exactly one predecessor district reports a yield (568 values), so yields of merged districts are never averaged. MODIS is dated at the end of each composite; all statistics that use yields are fitted per fold on training years (Section~\ref{sec:data}).
\textit{Uses.} Rolling evaluation of yield models at season end and in season. Not suited to field-level decisions, to years before 2000, or to random splits (Section~\ref{sec:disc:measure}).
\textit{Distribution and licences.} Hugging Face dataset and GitHub release v1.0.0, with a planned archive DOI. Source licences: Destatis, Data Licence Germany Attribution 2.0; DWD and SoilGrids, CC BY 4.0; ERA5-Land, Copernicus licence; MODIS, NASA open data policy; CORINE Land Cover and Copernicus DEM, free use with attribution under Copernicus terms; census areas~\cite{duden2024germanyields}, CC BY 4.0; GISCO boundaries, EuroGeographics attribution.
\textit{Maintenance.} By the first author; new seasons are added with a rebuild check that refuses changed inputs for earlier seasons; errata in the repository.

\section{Inputs, districts and dataset details}
\label{app:inputs}

\begin{table*}[!tp]
	\centering
	\footnotesize
	\caption{All inputs. Daily inputs (69) enter every network; static inputs (23) only the TFT. Group sizes as in Fig.~\ref{fig:appfig}b.}
	\label{tab:inputs_all}
	\setlength{\tabcolsep}{4pt}
	\begin{tabular}{@{}L{3.4cm}rL{10.2cm}L{2.4cm}@{}}
		\toprule
		Group & $n$ & Inputs & Source \\
		\midrule
		Station weather & 9 & maximum and minimum temperature, precipitation, relative humidity, wind speed; missing flags for the first four & DWD, ERA5-Land \\
		Soil water and energy & 11 & soil water of three layers, 7-day root-zone soil water, surface solar radiation, VPD, potential evaporation, climatic water balance, ratio of actual to potential evaporation, soil temperature, snow depth & ERA5-Land \\
		Indicators & 4 & heavy rain, wet soil, frost without snow cover, hot and dry day & derived \\
		Weather and soil anomalies & 7 & district-month anomalies of maximum and minimum temperature, precipitation, climatic water balance, VPD, root-zone soil water, solar radiation & derived \\
		MODIS & 14 & NDVI, EVI, LAI, fPAR over arable land and their district-month anomalies; observed and carried-forward flags and age of the last NDVI and LAI composite & MODIS, CORINE \\
		Crop stages & 13 & sowing, emergence, stem elongation, heading or flowering, ripeness, harvest as step inputs with missing flags; days since last stage & DWD phenology \\
		Stage weather totals & 9 & growing degree days, precipitation, climatic water balance, heat days since sowing; the same over grain filling plus its length & derived \\
		Calendar & 2 & sine and cosine of the day of year & -- \\
		\midrule
		Static (TFT only) & 23 & sand, clay, organic carbon, pH, bulk density, imputation flag; elevation mean, standard deviation and maximum, slope mean and standard deviation, aspect sine and cosine; one-hot crop (10) & SoilGrids, COP-DEM \\
		\bottomrule
	\end{tabular}
\end{table*}

\begin{table}[!tp]
	\centering
	\footnotesize
	\caption{Yields per crop. Values: district-crop-years with a reported yield, 2000--2025; Cov.: share of the $367\times26$ grid; Test: rows in the test years 2010--2025; Mean: mean district yield over 2010--2025 test rows (dt/ha).}
	\label{tab:crops_data}
	\setlength{\tabcolsep}{3.2pt}
	\begin{tabular}{@{}lrrrrr@{}}
		\toprule
		Crop & Values & Districts & Cov.\ (\%) & Test & Mean \\
		\midrule
		Winter wheat & 8,286 & 364 & 86.8 & 4,803 & 74.0 \\
		Winter barley & 7,957 & 363 & 83.4 & 4,536 & 68.6 \\
		Rye & 6,438 & 355 & 67.5 & 3,203 & 56.5 \\
		Triticale & 6,608 & 353 & 69.3 & 3,394 & 60.9 \\
		Winter rapeseed & 7,470 & 357 & 78.3 & 4,195 & 36.6 \\
		Spring barley & 6,876 & 356 & 72.1 & 3,652 & 51.2 \\
		Oats & 6,553 & 362 & 68.7 & 3,332 & 46.0 \\
		Silage maize & 7,618 & 363 & 79.8 & 4,372 & 439.3 \\
		Potatoes & 6,101 & 355 & 63.9 & 2,916 & 387.2 \\
		Sugar beet & 5,511 & 306 & 57.8 & 2,980 & 733.8 \\
		\midrule
		All & 69,418 & 367 & & 37,383 & \\
		\bottomrule
	\end{tabular}
\end{table}

\begin{table*}[!tp]
	\centering
	\footnotesize
	\caption{Only CY-Bench and ABSOLUT release their prepared data; no released dataset combines daily inputs, satellite indices and crop stages for all major German crops. Studies and datasets closest to this work. Years: yield years used. Inputs: W weather, S soil, M satellite, P phenology, C crop-model output. Data, code: prepared dataset and code released (``yields'': only the yield source is public; ``part'': a sample). ``Re-run'': whether we repeated the study's split with our pipeline (Section~\ref{sec:res:papers}). Facts from each paper's text, data statement and repository; ``n.s.'': not stated.}
	\label{tab:rw}
	\setlength{\tabcolsep}{3pt}
	\begin{tabular}{@{}L{2.6cm}L{2.0cm}L{2.3cm}L{2.5cm}L{1.9cm}lllll@{}}
		\toprule
		Study & Region, unit & Crops & Model & Test design & Years & Inputs & Data & Code & Re-run \\
		\midrule
		Srivastava et al.~\cite{srivastava2022cnn} & DE, 271 districts & winter wheat & CNN & single years 2017--2019 & 1999--2019 & W S P & n.s. & n.s. & yes \\
		CropFusionNet~\cite{srivastava2026cropfusionnet} & DE, NUTS-3 & wheat, silage maize, winter barley & TFT-inspired transformer & 2022--2024 & 2001--2024 & W S M P & no & yes & yes \\
		AgroForecast-DE~\cite{agroforecastde} & DE, NUTS-3 & wheat, silage maize & CropFusionNet; scored test outputs use observed weather & 2023--2024 & n.s. & W S P & no & yes & same rows \\
		Baatz~\cite{baatz2025generalization} & DE, NUTS-3 & winter wheat & XGBoost, RF, LSTM, TCN & random and temporal & 2000--2022 & W & yields & n.s. & no \\
		Lischeid et al.~\cite{lischeid2022germany} & DE, 351 counties & 4 crops & explanatory ML & explanatory & 1978--2017 & W S & n.s. & n.s. & no \\
		Conradt~\cite{conradt2022absolut} & DE, about 300 districts & major crops & per-district regression & leave-one-year-out & 1999--2020 & W & yes & yes & no \\
		Paudel et al.~\cite{paudel2022ml} & 9 EU countries & 6 crops & classical ML & per year & 1999--2018 & W S M C & part & yes & no \\
		JRC MARS~\cite{vandervelde2019mars} & EU, national & cereals, oilseeds, roots & crop models, statistics & operational & -- & -- & -- & -- & 2025 only \\
		CY-Bench~\cite{kallenberg2026cybench} & 25+ countries & maize, wheat & ML baselines & leave-one-year-out & by country & W S M & yes & yes & no \\
		\midrule
		This work & DE, 367 districts & 10 field crops & 3 transformers + error memory & 16 rolling years & 2000--2025 & W S M P & yes & yes & -- \\
		\bottomrule
	\end{tabular}
\end{table*}

Table~\ref{tab:inputs_all} lists all inputs and Table~\ref{tab:crops_data} the yields per crop. Over the 367 districts, ERA5-Land fills 25.1\,\% of temperature and 23.2\,\% of precipitation district-days; where both exist, daily maximum temperature agrees at $r = 0.987$ (bias $-0.72\,^\circ$C) and precipitation at $r = 0.686$. Averaging MODIS over arable land passed an early test (67 of 100 crop-years more accurate, 59 needed); per-crop masks from the EU crop map~\cite{dandrimont2021eucropmap} did not help.

\label{app:districts}
{\raggedright\textit{Districts without yields.} DE117 Heilbronn, DE121 Baden-Baden, DE122 Karlsruhe, DE125 Heidelberg, DE126 Mannheim, DE129 Pforzheim, DE131 Freiburg im Breisgau, DE300 Berlin, DE401 Brandenburg an der Havel, DE501 Bremen, DE502 Bremerhaven, DE600 Hamburg, DE803 Rostock, DE804 Schwerin, DE943 Oldenburg, DE945 Wilhelmshaven, DEA18 Remscheid, DEA19 Solingen, DEA31 Bottrop, DEA32 Gelsenkirchen, DEB11 Koblenz, DEB21 Trier, DEB31 Frankenthal, DEB32 Kaiserslautern, DEB33 Landau, DEB34 Ludwigshafen, DEB35 Mainz, DEB36 Neustadt an der Weinstra\ss e, DEB37 Pirmasens, DEB38 Speyer, DEB39 Worms, DEB3A Zweibr\"ucken, DEG03 Jena and DEG04 Suhl. Four further districts have yields only before 2010 and therefore no test rows (367 against 363 districts): DE144, DEA13, DEA14 and DEA16.\par}

\section{Baseline details and version log}
\label{app:versions}

\begin{table}[!tp]
	\centering
	\footnotesize
	\caption{Settings of the three networks and the LSTM reference. Shared: MSE loss on $z$, AdamW (weight decay 0.05), batch 128, $\leq$120 epochs, early stopping after 15, 120-minute limit, 3 seeds, 220 steps per season.}
	\label{tab:hyper}
	\setlength{\tabcolsep}{2pt}
	\begin{tabular}{@{}lcccc@{}}
		\toprule
		& iTransformer & TFT & PatchTST & LSTM \\
		\midrule
		Token & per variable & per step & per patch & per step \\
		Model dimension & 128 & 64 & 128 & 128 \\
		Layers & 3 & LSTM + 1 attn. & 4 & 2 \\
		Heads & 8 & 4 & 8 & -- \\
		Feed-forward & 256 & -- & 512 & -- \\
		Patch / stride & -- & -- & 8 / 4 & -- \\
		Static inputs & no & yes & no & no \\
		Learning rate & $5\cdot10^{-4}$ & $5\cdot10^{-4}$ & $3\cdot10^{-4}$ & $10^{-3}$ \\
		Dropout & 0.15 & 0.15 & 0.15 & 0.20 \\
		Parameters & 0.43\,M & 0.22\,M & 1.27\,M & 0.23\,M \\
		\midrule
		Fine-tuning & \multicolumn{4}{c}{none, or lr $\{10^{-4}, 3\cdot10^{-5}\}\times$ dropout $\{0.15, 0.30\}$} \\
		& \multicolumn{4}{c}{$\leq$20 epochs, patience 4, chosen on validation year} \\
		Ensemble & \multicolumn{3}{c}{weights 1/3 each, fixed in advance; 9 networks} & -- \\
		\bottomrule
	\end{tabular}
\end{table}

\begin{algorithm}[t]
	\DontPrintSemicolon
	\caption{\yf{}: rolling end-of-season estimate for test year $Y$}\label{alg:yf}
	\KwData{inputs; yields $y_{dct}$ (district $d$, crop $c$, year $t$); earlier rolling estimates $p_{dct}$}
	$\mathcal T \gets \{t \leq Y-2\}$, \ $\mathcal V \gets \{Y-1\}$\;
	fit $y^{\mathrm{hist}}_{dc}$ and $\sigma_c$ on $\mathcal T$ (Eq.~\ref{eq:normal}); $z_{dct} \gets (y_{dct} - y^{\mathrm{hist}}_{dc})/\sigma_c$\;
	\ForEach{network $k \in \{$iTransformer, TFT, PatchTST$\}$, seed $s \in \{42,43,44\}$}{
		train one network for all crops on $\mathcal T$ (early stopping on $\mathcal V$); fine-tune per crop, keep the candidate with the lowest loss on $\mathcal V$\;
		$\hat z_{dcY}^{ks} \gets$ prediction for $Y$ of the copy kept for crop $c$\;
	}
	$p_{dcY} \gets y^{\mathrm{hist}}_{dc} + \sigma_c \cdot \frac{1}{9}\sum_{k,s} \hat z_{dcY}^{ks}$\;
	$m_{dcY} \gets$ mean of $\ln(p_{dct}/y_{dct})$, $Y{-}3 \le t \le Y{-}1$; \ $\lambda_Y \gets \arg\min_{\lambda}$ MAPE of $p_{dct} e^{-\lambda m_{dct}}$, $2011 \leq t < Y$\;
	\KwRet{$p^{\mathrm{YF}}_{dcY} = p_{dcY} \exp(-\lambda_Y m_{dcY})$}
\end{algorithm}

\begin{table*}[!tp]
	\centering
	\scriptsize
	\caption{All versions. Plan: date the written plan was made (2026). From v7 on, Acc.\ compares the new version with the main model of the time on 2010--2015 (\%); $P_S$: share of resamples with higher macro skill (0.95 needed). v1--v5 used the sign test on 2016--2025.}
	\label{tab:versions}
	\setlength{\tabcolsep}{4pt}
	\begin{tabular}{@{}llL{8.2cm}L{6.0cm}@{}}
		\toprule
		Version & Plan & Change tested & Outcome \\
		\midrule
		v1 & 26 Sep & iTransformer; full crop year for winter crops; wet and winter indicators; MODIS over arable land & arable-land MODIS confirmed (67/100 crop-years, 59 needed); others not, carried forward by the count rule \\
		v2 & 28 Sep & data from 2000; observed crop stages; separate national component & none confirmed \\
		v3 & 29 Sep & harvest date; weather totals per stage; district anomalies & none confirmed; carried forward by the count rule \\
		v4 & 29 Sep & trend tested on yearly means; per-crop fine-tuning & neither confirmed; carried forward; main model until v12 \\
		v5 & 30 Sep & national gate; separate autumn- and spring-crop models & not confirmed; count rule found to be inconsistent \\
		v6 & 1 Oct & new scores, decision rule and window 2010--2015 (no model) & rule used from v7 on \\
		v7 & 1 Oct & recent yields as inputs, 5-year baseline & Acc.\ 88.74 vs 88.32, $P_S$ 0.874: not adopted \\
		v8 & 2 Oct & satellite flowering index for rapeseed & rapeseed $P_S$ 0.83: not adopted \\
		v9 & 3 Oct & blend of 5-year and long-term baseline & Acc.\ 88.63 vs 88.32, $P_S$ 0.84: not adopted \\
		v10 & 3 Oct & yields by district code, ERA5-Land weather everywhere, district trend reference, MODIS end-of-period dates & Acc.\ 87.67 vs 88.27, $P_S$ 0.003: worse \\
		v11 & 4 Oct & undo each v10 change separately (diagnostic) & ERA5-Land everywhere was the harmful part \\
		v12 & 4 Oct & corrected yields, station weather first, reliable training series & 88.27 vs 88.27, $P_S$ 0.50 (tie); adopted as base for its corrected data (about 80 more districts) \\
		v13 & 5 Oct & MODIS over each crop's own fields & Acc.\ 88.25 vs 88.32, $P_S$ 0.08: not adopted \\
		v14 & 6 Oct & DWD HYRAS 1\,km gridded weather & Acc.\ 88.22 vs 88.32, $P_S$ 0.24: not adopted \\
		v15 & 8 Oct & district error memory & Acc.\ 88.48 vs 88.32, $P_S$ 0.984: \textbf{adopted} \\
		v15b & 8 Oct & training weighted by crop area & Acc.\ 88.45 vs 88.48, $P_S$ 0.39: not adopted \\
		v16 & 9 Oct & references without a network; data quality; intervals; forecasts 2026, 2027 & network adds skill on 2010--2015 \\
		v17 & 10 Oct & TFT and PatchTST on the same protocol & TFT 88.76, $P_S$ 0.664; PatchTST 87.81, $P_S$ 0.001: not adopted \\
		v18 & 11 Oct & equal-weight ensemble of the three networks + memory & Acc.\ 88.80 vs 88.48, $P_S$ 0.967: \textbf{adopted as \yf{}} \\
		v19 & 12 Oct & scaling of the national swing; recalibrated intervals & Acc.\ 88.79 vs 88.80, $P_S$ 0.635: not adopted \\
		v20 & 12 Oct & crop stress inputs at critical stages; in-season estimates & Acc.\ 88.82 vs 88.80, $P_S$ 0.563: not adopted \\
		\bottomrule
	\end{tabular}
\end{table*}

\begin{figure*}[!tp]
	\centering
	\includegraphics[width=0.76\textwidth]{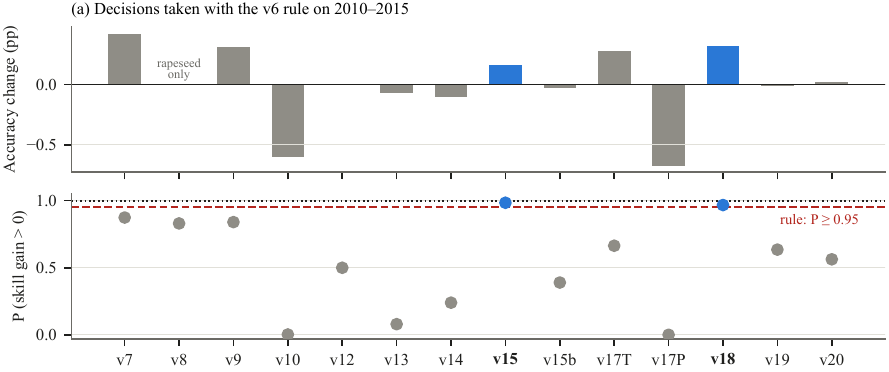}\\[5pt]
	\includegraphics[width=0.76\textwidth]{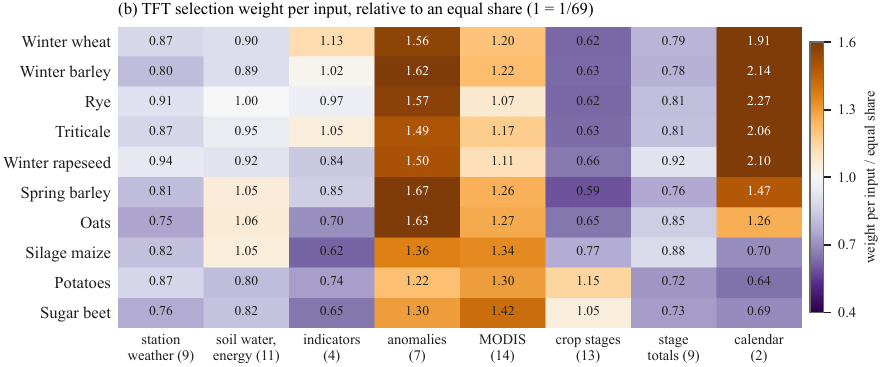}
	\caption{(a) The 14 decisions taken with the v6 rule on 2010--2015: accuracy of the new version minus the main model of the time (v8 was a rapeseed-only test), and share of resamples favouring the new version in macro skill (dashed: required 0.95; dotted: Bonferroni level for 14 decisions; blue: adopted). (b) TFT variable-selection weight per input of each group, relative to an equal share of 1/69 (number of inputs in brackets), mean over all test samples, folds and seeds. MODIS inputs get 1.07 to 1.42 times an equal share and crop stages 0.59 to 1.15 times. Selection weights show what the network attends to, not what improves accuracy: removing MODIS or the stages changes accuracy by less than 0.25\pp{} (Table~\ref{tab:inputs}).}
	\label{fig:appfig}
\end{figure*}

\begin{table*}[!tp]
	\centering
	\footnotesize
	\caption{Per-crop results over 2010--2025 (rows in Table~\ref{tab:crops_data}). Accuracy (\%) of \yf{} (YF), its members with memory (TFT, iTr., Patch), XGBoost + memory (XGB), the 5-year average (5y) and the normal (LT); $R^2$ within the crop on absolute yields; RMSE in dt/ha; skill $S_c$ against the normal (Eq.~\ref{eq:skill}).}
	\label{tab:percrop}
	\setlength{\tabcolsep}{3.6pt}
	\begin{tabular}{@{}lrrrrrrr@{\hspace{7pt}}rrrr@{\hspace{7pt}}rrr@{\hspace{7pt}}rrr@{}}
		\toprule
		& \multicolumn{7}{c}{Accuracy (\%)} & \multicolumn{4}{c}{$R^2$ within crop} & \multicolumn{3}{c}{RMSE (dt/ha)} & \multicolumn{3}{c}{Skill $S_c$} \\
		\cmidrule(r){2-8}\cmidrule(lr){9-12}\cmidrule(lr){13-15}\cmidrule(l){16-18}
		Crop & YF & TFT & iTr. & Patch & XGB & 5y & LT & YF & XGB & 5y & LT & YF & XGB & 5y & YF & XGB & 5y \\
		\midrule
Winter wheat & 91.74 & 91.92 & 91.02 & 91.17 & 90.96 & 90.74 & 90.57 & 0.58 & 0.52 & 0.48 & 0.46 & 7.5 & 8.1 & 8.3 & 0.22 & 0.10 & 0.05 \\
Winter barley & 90.33 & 90.24 & 89.75 & 89.95 & 89.64 & 88.61 & 88.07 & 0.58 & 0.51 & 0.42 & 0.36 & 8.0 & 8.6 & 9.3 & 0.34 & 0.24 & 0.10 \\
Rye & 87.89 & 88.48 & 87.13 & 86.48 & 86.26 & 86.12 & 85.77 & 0.61 & 0.53 & 0.51 & 0.49 & 8.1 & 8.9 & 9.2 & 0.24 & 0.08 & 0.03 \\
Triticale & 89.41 & 89.11 & 89.12 & 88.60 & 87.67 & 87.82 & 87.32 & 0.54 & 0.41 & 0.41 & 0.37 & 7.9 & 8.9 & 8.9 & 0.26 & 0.06 & 0.05 \\
Winter rapeseed & 87.46 & 88.53 & 86.82 & 85.30 & 87.00 & 86.08 & 86.55 & 0.28 & 0.21 & 0.12 & 0.17 & 5.4 & 5.6 & 5.9 & 0.14 & 0.05 & $-0.06$ \\
Spring barley & 86.79 & 86.06 & 86.62 & 86.74 & 86.32 & 85.60 & 84.42 & 0.38 & 0.38 & 0.33 & 0.22 & 8.3 & 8.3 & 8.6 & 0.21 & 0.20 & 0.14 \\
Oats & 84.83 & 84.48 & 85.08 & 83.66 & 84.95 & 83.46 & 82.02 & 0.54 & 0.56 & 0.45 & 0.42 & 7.9 & 7.7 & 8.6 & 0.21 & 0.24 & 0.06 \\
Silage maize & 90.32 & 90.38 & 90.32 & 89.30 & 90.28 & 86.17 & 86.03 & 0.63 & 0.62 & 0.33 & 0.34 & 51.0 & 52.0 & 68.5 & 0.44 & 0.42 & 0.00 \\
Potatoes & 86.54 & 86.35 & 86.25 & 85.87 & 86.18 & 83.88 & 83.33 & 0.56 & 0.54 & 0.41 & 0.39 & 60.7 & 62.3 & 70.5 & 0.28 & 0.24 & 0.03 \\
Sugar beet & 90.87 & 90.74 & 90.40 & 89.79 & 89.84 & 88.29 & 87.28 & 0.52 & 0.43 & 0.24 & 0.18 & 82.1 & 90.3 & 103.7 & 0.42 & 0.30 & 0.08 \\
\midrule
Mean & & & & & & & & 0.52 & 0.47 & 0.37 & 0.34 & & & & 0.275 & 0.195 & 0.048 \\
		\bottomrule
	\end{tabular}
\end{table*}

\begin{table}[!tp]
	\centering
	\scriptsize
	\caption{How the parts of \yf{} entered the model.}
	\label{tab:entry}
	\setlength{\tabcolsep}{3pt}
	\begin{tabular}{@{}L{3.6cm}lL{3.4cm}@{}}
		\toprule
		Part & Version & How it entered \\
		\midrule
		MODIS over arable land & v1 & passed (67/100) \\
		District error memory & v15 & passed ($P_S = 0.984$) \\
		Ensemble of three networks & v18 & passed ($P_S = 0.967$) \\
		\midrule
		Full crop year; wet and winter indicators & v1 & carried forward by count rule \\
		Data from 2000 & v2 & no gain; kept as data basis \\
		Crop stages, stage totals, anomalies & v2, v3 & carried forward by count rule \\
		Trend test on yearly means; per-crop fine-tuning & v4 & carried forward; trend would pass the v6 rule \\
		Corrected yields, station weather first & v12 & tie; adopted for corrected data \\
		iTransformer settings & before v1 & not tested \\
		\bottomrule
	\end{tabular}
\end{table}

\begin{table}[!tp]
	\centering
	\footnotesize
	\caption{Comparisons on the same rows. $\Delta$: accuracy difference (pp) of the first estimate, with its 90\,\% interval; $P_S$: share of resamples with higher macro skill. m.: memory; XGB: XGBoost; ridge/cr.: ridge per crop.}
	\label{tab:ablation}
	\setlength{\tabcolsep}{2.5pt}
	\begin{tabular}{@{}llrcc@{}}
		\toprule
		Comparison & Window & $\Delta$ (pp) & 90\,\% interval & $P_S$ \\
		\midrule
		\yf{} vs iTr.\ + m. & 2010--15 & +0.32 & [$-0.02$, 0.67] & 0.967 \\
		& 2016--25 & +0.43 & [0.24, 0.61] & 1.000 \\
		\yf{} vs TFT + m. & 2010--15 & +0.04 & & 0.742 \\
		& 2016--25 & $-0.10$ & & 0.217 \\
		& 2010--25 & $-0.04$ & [$-0.30$, 0.21] & 0.551 \\
		\yf{} vs PatchTST + m. & 2010--25 & +0.92 & & 1.000 \\
		\yf{} vs XGB + m. & 2010--15 & +1.21 & [0.56, 1.87] & 0.997 \\
		& 2016--25 & +0.21 & [$-0.07$, 0.50] & 0.837 \\
		iTr.\ + m.\ vs XGBoost & 2010--15 & +1.01 & & 0.989 \\
		iTr.\ + m.\ vs XGB + m. & 2016--25 & $-0.22$ & & 0.071 \\
		\yf{} vs XGB + m. & 2010--25 & +0.68 & [0.29, 1.09] & 0.998 \\
		\yf{} vs LSTM + m. & 2010--15 & +0.99 & [0.59, 1.40] & 1.000 \\
		& 2016--25 & +0.62 & [0.12, 1.13] & 0.978 \\
		& 2010--25 & +0.79 & [0.45, 1.13] & 1.000 \\
		XGB + m.\ vs LSTM + m. & 2016--25 & +0.41 & [$-0.07$, 0.93] & 0.912 \\
		iTr.\ + m.\ vs LSTM + m. & 2016--25 & +0.19 & [$-0.38$, 0.78] & 0.523 \\
		LSTM + m.\ vs PatchTST + m. & 2016--25 & +0.24 & [$-0.30$, 0.72] & 0.825 \\
		\yf{} vs ridge + m. & 2010--15 & +1.14 & [0.65, 1.58] & 1.000 \\
		& 2016--25 & +1.46 & [0.30, 3.43] & 1.000 \\
		XGB + m.\ vs ridge + m. & 2010--15 & $-0.07$ & [$-0.80$, 0.59] & 0.591 \\
		& 2016--25 & +1.26 & [0.00, 3.24] & 0.981 \\
		\yf{} vs ridge/cr.\ + m. & 2010--25 & +0.67 & [0.34, 0.99] & 1.000 \\
		XGB + m.\ vs ridge/cr.\ + m. & 2010--25 & $-0.02$ & [$-0.53$, 0.50] & 0.621 \\
		Memory on 3 networks & 2010--25 & +0.33 & & -- \\
		\bottomrule
	\end{tabular}
\end{table}

Table~\ref{tab:hyper} gives the network settings and Algorithm~\ref{alg:yf} the rolling procedure. The trend $b_c$ in Eq.~\eqref{eq:normal} is the least-squares slope of the yearly mean residual against the centred year, kept if $p < 0.01$ and $|b_c|$ times half the training period exceeds 0.25 residual standard deviations. The networks have 0.43\,M, 0.22\,M and 1.27\,M parameters and took about 317 GPU hours on NVIDIA L40/L40S GPUs (without LSTM, ablations and rejected versions); the 120-minute limit ended 4 of 153 training runs (144 rolling, 9 for 2026). Table~\ref{tab:versions} lists all versions, Fig.~\ref{fig:appfig}a the 14 decisions on 2010--2015 and Table~\ref{tab:entry} how each part entered the model; Table~\ref{tab:ablation} gives the pairwise comparisons behind Section~\ref{sec:res:main}. Most rejected changes mean ``no detectable gain'': with six decision years a test detects macro-skill differences of about 0.07 to 0.12. Two of 14 decisions would be adopted by chance with probability about 0.15. 1\,km DWD HYRAS weather~\cite{rauthe2013hyras} matches stations far better than ERA5-Land but did not improve the estimates.

\section{Additional results}
\label{app:more}

\begin{table}[!tp]
	\centering
	\footnotesize
	\caption{Accuracy (\%) by class of crop-year, 2010--2025. Poor: mean district yield $\geq$10\,\% below the normal (15 crop-years in six seasons: 2011, 2013, 2018, 2019, 2022, 2023); good: $\geq$10\,\% above (27); calm: the rest (118). Dist.: district; Nat.: national.}
	\label{tab:seasons}
	\setlength{\tabcolsep}{3pt}
	\begin{tabular}{@{}lrrrrrr@{}}
		\toprule
		& \multicolumn{2}{c}{Poor} & \multicolumn{2}{c}{Good} & \multicolumn{2}{c}{Calm} \\
		Estimate & Dist. & Nat. & Dist. & Nat. & Dist. & Nat. \\
		\midrule
		\yf{} & 82.58 & 92.03 & 88.99 & 91.56 & 89.45 & 95.76 \\
		Three networks, no memory & 81.92 & 91.83 & 88.79 & -- & 89.12 & -- \\
		XGBoost + memory & 81.37 & 90.58 & 87.64 & -- & 89.00 & -- \\
		XGBoost, no memory & 80.73 & 90.68 & -- & -- & -- & -- \\
		Ridge pooled + memory & 82.22 & -- & 87.44 & -- & 88.10 & -- \\
		5-year average & 72.42 & 79.93 & 87.42 & 89.08 & 88.34 & 94.77 \\
		Long-term normal & 72.78 & 80.91 & 85.97 & 87.22 & 88.01 & 95.19 \\
		\bottomrule
	\end{tabular}
\end{table}

\begin{table}[!tp]
	\centering
	\footnotesize
	\caption{80\,\% ranges, 2019--2025 (13,398 rows): estimate plus the per-crop 10th and 90th percentiles of its own errors in 2016 to $Y-1$. Coverage and mean width in \%; interval score ($\alpha = 0.2$) and mean pinball loss ($\tau = 0.1, 0.9$), both relative to the reported yield, in \%; lower is better.}
	\label{tab:intervals}
	\setlength{\tabcolsep}{4pt}
	\begin{tabular}{@{}lrrrr@{}}
		\toprule
		Estimate & Cover. & Width & Int.\ score & Pinball \\
		\midrule
		\yf{} & 77.6 & 32.7 & 51.8 & 2.59 \\
		TFT + memory & 78.2 & 32.5 & 51.5 & 2.58 \\
		XGBoost + memory & 77.9 & 32.5 & 52.1 & 2.60 \\
		Ridge per crop + memory & 79.0 & 34.5 & 53.2 & 2.66 \\
		5-year average & 79.5 & 40.6 & 59.6 & 2.98 \\
		Long-term normal & 81.4 & 39.7 & 60.8 & 3.04 \\
		\bottomrule
	\end{tabular}
\end{table}

\begin{table}[!tp]
	\centering
	\footnotesize
	\caption{Effect of the split on apparent skill, 2010--2025. Lower block: estimates given the test year's reported yields of other districts, as non-temporal splits allow. ``$\times$ state'': base times the leave-one-district-out mean of $\ln(y/\text{base})$ over the other districts of the same state, crop and year (national mean if alone, 52 rows). $R^2$: mean within crops.}
	\label{tab:measure}
	\setlength{\tabcolsep}{3pt}
	\begin{tabular}{@{}lrrrr@{}}
		\toprule
		Estimate & Acc.\,\% & $R^2$ & Skill & $\pm$10\,\% \\
		\midrule
		\yf{} (temporal split) & 88.81 & 0.522 & 0.275 & 57.6 \\
		5-year average & 86.88 & 0.370 & 0.048 & 51.7 \\
		Long-term normal & 86.39 & 0.339 & 0 & 49.0 \\
		\midrule
		Normal $\times$ national & 89.32 & 0.563 & 0.330 & 61.3 \\
		Normal $\times$ state & 91.03 & 0.668 & 0.488 & 69.6 \\
		LOYO normal $\times$ state$^\ast$ & 91.49 & 0.700 & 0.539 & -- \\
		5-year average $\times$ state & 91.46 & 0.693 & 0.530 & 71.3 \\
		XGB + memory $\times$ state & 91.69 & 0.710 & 0.554 & 72.4 \\
		\yf{} $\times$ state & 91.77 & 0.714 & 0.560 & 73.0 \\
		\bottomrule
		\multicolumn{5}{@{}l@{}}{\scriptsize $^\ast$normal fitted on all other years (leave-one-year-out), 37,247 rows.}
	\end{tabular}
\end{table}

\textit{Leaderboard statistics} (Table~\ref{tab:leaderboard}). In 2016--2025, \yf{} against XGBoost with memory: +0.21\pp{} [$-0.07$, 0.50], $P_S = 0.84$, sign-flip $p = 0.14$, six of ten years positive; XGBoost has a slightly higher share within $\pm10\,\%$. Against the per-crop ridge: sign-flip $p = 0.06$. Over 2010--2025: XGBoost +0.68\pp{} [0.29, 1.09], sign-flip $p = 0.008$; per-crop ridge +0.67\pp{} [0.34, 0.99], $p = 0.004$. The pooled ridge is fragile (one failed fold, 2023) and is 1.46\pp{} behind in 2016--2025. TFT with memory against the ensemble: $P_S = 0.55$, sign-flip $p = 0.59$. Picking the best member per crop on 2010--2015 would have lost 0.21\pp{} on 2016--2025.

\textit{LSTM reference.} \yf{} leads the LSTM with memory in 13 of 16 years (sign-flip $p = 0.044$ in 2016--2025, 0.001 over 2010--2025). In 2016--2025 the LSTM is ahead for rye (87.52 against 87.09\,\%) and winter wheat (91.86 against 91.64\,\%) and behind for the other eight crops. Without memory its three seeds score 87.05 to 87.50\,\% in 2016--2025 and their average 87.58\,\%; the memory adds 0.61\pp{} there and 0.37\pp{} over 2010--2025. It was trained on one NVIDIA RTX 4090 with a data loader that needs less memory; on two folds this loader gave the same inputs as the original and, with the stored PatchTST networks, the same estimates.

\begin{table}[!tp]
	\centering
	\footnotesize
	\caption{The gain over the simple references does not depend on the changing set of districts or on one year. Accuracy difference of \yf{} minus each reference (pp). 95\,\%: whole-year bootstrap interval. W/o 1 yr: smallest/largest difference when one test year is left out. Balanced: the 1,301 district-crop series (250 districts) with a reported yield in all 16 test years.}
	\label{tab:sens}
	\setlength{\tabcolsep}{1.6pt}
	\scriptsize
	\begin{tabular}{@{}lrccrc@{}}
		\toprule
		& \multicolumn{3}{c}{All rows} & \multicolumn{2}{c@{}}{Balanced panel} \\
		\cmidrule(lr){2-4}\cmidrule(l){5-6}
		\yf{} minus & $\Delta$ & 95\,\% & w/o 1 yr & $\Delta$ & 95\,\% \\
		\midrule
		\multicolumn{6}{@{}l}{\textit{2016--2025 (19,665 rows; balanced 13,010)}} \\
		5-year avg. & +2.62 & [0.91, 4.98] & 1.59/2.97 & +2.82 & [1.10, 5.29] \\
		Normal & +2.87 & [1.34, 4.62] & 2.22/3.20 & +2.80 & [1.39, 4.50] \\
		XGB + m. & +0.21 & [$-0.11$, 0.55] & 0.11/0.29 & +0.28 & [$-0.11$, 0.71] \\
		LSTM + m. & +0.62 & [0.04, 1.24] & 0.42/0.79 & +0.65 & [0.08, 1.28] \\
		TFT + m. & $-0.10$ & [$-0.32$, 0.09] & $-0.16$/$-0.04$ & $-0.13$ & [$-0.37$, 0.08] \\
		\midrule
		\multicolumn{6}{@{}l}{\textit{2010--2025 (37,383 rows; balanced 20,816)}} \\
		5-year avg. & +1.92 & [0.92, 3.36] & 1.37/2.12 & +2.32 & [1.14, 4.00] \\
		Normal & +2.42 & [1.57, 3.47] & 2.07/2.60 & +2.62 & [1.69, 3.74] \\
		XGB + m. & +0.68 & [0.22, 1.17] & 0.50/0.77 & +0.73 & [0.21, 1.31] \\
		LSTM + m. & +0.79 & [0.39, 1.19] & 0.70/0.89 & +0.75 & [0.31, 1.21] \\
		TFT + m. & $-0.04$ & [$-0.35$, 0.26] & $-0.12$/0.06 & $-0.05$ & [$-0.39$, 0.27] \\
		\bottomrule
	\end{tabular}
\end{table}

\textit{Sensitivity} (Table~\ref{tab:sens}). On the balanced panel the MAPE is lower for every estimate (\yf{} 9.6\,\%, 5-year average 12.4\,\% in 2016--2025), but the order is the same; this tests the changing sample, not the quality of the early labels. Leaving out 2018 lowers the gain over the 5-year average in 2016--2025 from 2.62 to 1.59\pp, the largest effect of any year; without it \yf{} still leads both simple references and stays level with XGBoost and the TFT. The small lead over the LSTM holds without any single year and on the balanced panel.

\begin{figure*}[!tp]
	\centering
	\includegraphics[width=\textwidth]{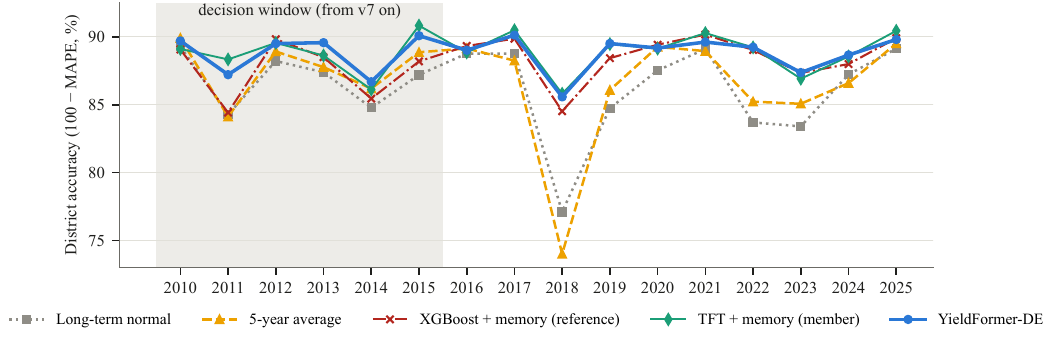}
	\caption{District accuracy per test year. Shaded: the decision window 2010--2015. The 5-year average fails in 2018, 2019, 2022 and 2023; \yf{} and XGBoost + memory lose much less. Values in Table~\ref{tab:years}.}
	\label{fig:years}
\end{figure*}

\begin{figure*}[!tp]
	\centering
	\includegraphics[width=0.92\textwidth]{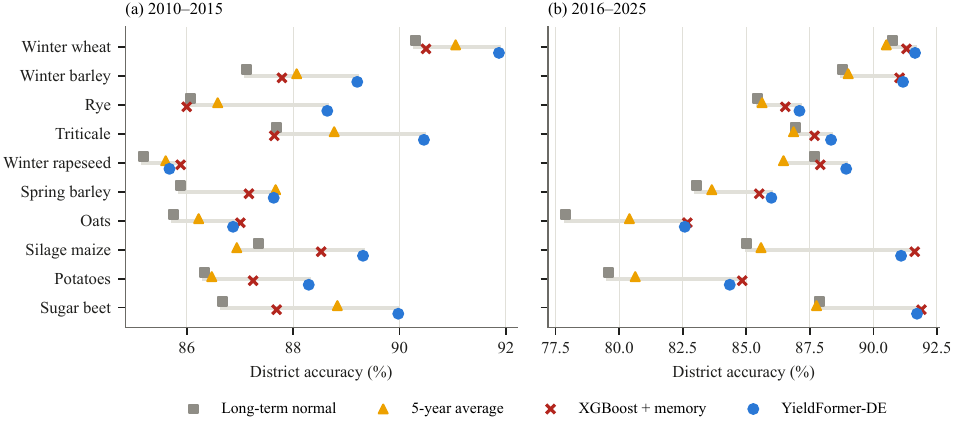}
	\caption{District accuracy per crop in the two windows (autumn-sown crops first). In 2016--2025, XGBoost + memory is level with or slightly ahead of \yf{} for silage maize, potatoes, sugar beet and oats.}
	\label{fig:crops}
\end{figure*}

\begin{table}[!tp]
	\centering
	\footnotesize
	\caption{District accuracy (\%) per test year: \yf{} (YF), TFT + memory, XGBoost + memory (XGB), 5-year average (5y), normal (LT); $\lambda_Y$: memory factor.}
	\label{tab:years}
	\setlength{\tabcolsep}{3pt}
	\begin{tabular}{@{}lrrrrrrr@{}}
		\toprule
		Year & Rows & YF & TFT & XGB & 5y & LT & $\lambda_Y$ \\
		\midrule
		2010 & 3,106 & 89.71 & 89.11 & 89.07 & 89.91 & 89.29 & 0 \\
		2011 & 2,962 & 87.22 & 88.34 & 84.42 & 84.12 & 84.28 & 0 \\
		2012 & 2,997 & 89.51 & 89.56 & 89.83 & 88.92 & 88.22 & 0 \\
		2013 & 2,904 & 89.58 & 88.63 & 88.50 & 87.77 & 87.39 & 0.10 \\
		2014 & 2,907 & 86.69 & 86.12 & 85.45 & 86.19 & 84.78 & 0.15 \\
		2015 & 2,842 & 90.09 & 90.83 & 88.20 & 88.86 & 87.20 & 0.25 \\
		2016 & 2,205 & 89.02 & 88.85 & 89.33 & 89.15 & 88.77 & 0.30 \\
		2017 & 2,031 & 90.13 & 90.49 & 89.87 & 88.25 & 88.76 & 0.20 \\
		2018 & 2,031 & 85.58 & 85.81 & 84.52 & 74.00 & 77.10 & 0.25 \\
		2019 & 2,009 & 89.51 & 89.47 & 88.43 & 86.08 & 84.74 & 0.25 \\
		2020 & 1,978 & 89.18 & 89.13 & 89.43 & 89.26 & 87.53 & 0.30 \\
		2021 & 1,940 & 89.62 & 90.28 & 90.17 & 88.95 & 89.11 & 0.30 \\
		2022 & 1,922 & 89.24 & 89.23 & 89.03 & 85.23 & 83.70 & 0.30 \\
		2023 & 1,874 & 87.37 & 86.92 & 87.35 & 85.07 & 83.40 & 0.35 \\
		2024 & 1,854 & 88.66 & 88.56 & 88.00 & 86.59 & 87.23 & 0.35 \\
		2025 & 1,821 & 89.81 & 90.45 & 89.91 & 89.51 & 89.14 & 0.35 \\
		\bottomrule
	\end{tabular}
\end{table}

\begin{table}[!tp]
	\centering
	\footnotesize
	\caption{District accuracy (\%) per crop and window: \yf{} (YF), 5-year average (5y), normal (LT).}
	\label{tab:crops_windows}
	\setlength{\tabcolsep}{3pt}
	\begin{tabular}{@{}lrrrrrr@{}}
		\toprule
		& \multicolumn{3}{c}{2010--2015} & \multicolumn{3}{c}{2016--2025} \\
		Crop & YF & 5y & LT & YF & 5y & LT \\
		\midrule
		Winter wheat & 91.87 & 91.06 & 90.30 & 91.64 & 90.51 & 90.77 \\
		Winter barley & 89.21 & 88.07 & 87.12 & 91.17 & 89.01 & 88.79 \\
		Rye & 88.64 & 86.58 & 86.07 & 87.09 & 85.62 & 85.45 \\
		Triticale & 90.46 & 88.77 & 87.69 & 88.34 & 86.86 & 86.94 \\
		Winter rapeseed & 85.67 & 85.60 & 85.18 & 88.93 & 86.46 & 87.68 \\
		Spring barley & 87.63 & 87.67 & 85.87 & 85.99 & 83.64 & 83.04 \\
		Oats & 86.87 & 86.22 & 85.75 & 82.58 & 80.40 & 77.90 \\
		Silage maize & 89.31 & 86.94 & 87.35 & 91.09 & 85.58 & 85.02 \\
		Potatoes & 88.29 & 86.47 & 86.33 & 84.35 & 80.63 & 79.58 \\
		Sugar beet & 89.98 & 88.83 & 86.67 & 91.72 & 87.77 & 87.87 \\
		\bottomrule
	\end{tabular}
\end{table}

\begin{table}[!tp]
	\centering
	\footnotesize
	\caption{MAPE (\%) per federal state, 2010--2025, \yf{} and the 5-year average. City states are omitted.}
	\label{tab:states}
	\setlength{\tabcolsep}{4pt}
	\begin{tabular}{@{}lrrr@{}}
		\toprule
		State & Rows & \yf{} & 5-year avg. \\
		\midrule
		Baden-W\"urttemberg & 3,044 & 11.45 & 12.03 \\
		Bavaria & 10,066 & 11.38 & 13.11 \\
		Brandenburg & 2,012 & 16.50 & 20.71 \\
		Hesse & 2,624 & 9.41 & 10.71 \\
		Lower Saxony & 5,315 & 9.14 & 11.31 \\
		Mecklenburg-Western Pomerania & 874 & 12.23 & 14.81 \\
		North Rhine-Westphalia & 3,813 & 11.13 & 12.13 \\
		Rhineland-Palatinate & 1,434 & 10.91 & 11.48 \\
		Saarland & 485 & 12.36 & 13.35 \\
		Saxony & 1,717 & 9.48 & 12.55 \\
		Saxony-Anhalt & 1,696 & 14.30 & 18.33 \\
		Schleswig-Holstein & 1,559 & 10.19 & 12.12 \\
		Thuringia & 2,744 & 11.46 & 13.96 \\
		\bottomrule
	\end{tabular}
\end{table}

\begin{table}[!tp]
	\centering
	\footnotesize
	\caption{In-season district accuracy (\%) per crop, 2010--2025, \yf{} with inputs cut at 30 June and 31 July, at season end, and the 5-year average (5y). Bold: in-season estimate below the 5-year average.}
	\label{tab:inseason}
	\setlength{\tabcolsep}{4pt}
	\begin{tabular}{@{}lrrrr@{}}
		\toprule
		Crop & 30 June & 31 July & Season end & 5y \\
		\midrule
		Winter wheat & \textbf{89.94} & 91.40 & 91.74 & 90.74 \\
		Winter barley & 89.56 & 90.33 & 90.33 & 88.61 \\
		Rye & 87.09 & 87.89 & 87.89 & 86.12 \\
		Triticale & 87.89 & 89.06 & 89.41 & 87.82 \\
		Winter rapeseed & 87.43 & 87.46 & 87.46 & 86.08 \\
		Spring barley & \textbf{84.89} & 86.56 & 86.79 & 85.60 \\
		Oats & \textbf{83.30} & 84.03 & 84.83 & 83.46 \\
		Silage maize & \textbf{86.10} & 87.56 & 90.32 & 86.17 \\
		Potatoes & \textbf{83.73} & 84.79 & 86.54 & 83.88 \\
		Sugar beet & \textbf{87.77} & 88.82 & 90.87 & 88.29 \\
		\midrule
		All (district) & 86.99 & 88.01 & 88.81 & 86.88 \\
		All (national) & 92.18 & 93.61 & 94.70 & 92.42 \\
		\bottomrule
	\end{tabular}
\end{table}

\begin{table}[!tp]
	\centering
	\footnotesize
	\caption{End-of-season detection of the 15 poor crop-years at national level. Hits: poor crop-years with a predicted drop of at least the threshold; FA: false alarms among the 145 other crop-years. 30 June and 31 July: \yf{} with inputs cut at that date (Section~\ref{sec:res:inseason}).}
	\label{tab:detect}
	\setlength{\tabcolsep}{3pt}
	\begin{tabular}{@{}lrrrrrr@{}}
		\toprule
		& \multicolumn{2}{c}{Below normal} & \multicolumn{2}{c}{Drop $\geq$5\,\%} & \multicolumn{2}{c}{Drop $\geq$10\,\%} \\
		Estimate & Hits & FA & Hits & FA & Hits & FA \\
		\midrule
		\yf{} & 14 & 62 & 12 & 14 & 8 & 1 \\
		Three networks, no memory & -- & -- & 12 & 12 & 8 & 0 \\
		TFT + memory & -- & -- & 13 & 15 & -- & -- \\
		XGBoost + memory & -- & -- & 8 & 6 & -- & -- \\
		5-year average & 7 & 60 & 0 & 5 & 0 & 0 \\
		\yf{}, 30 June & -- & -- & 8 & 40 & -- & -- \\
		\yf{}, 31 July & -- & -- & 10 & 15 & -- & -- \\
		\bottomrule
	\end{tabular}
\end{table}

\begin{table}[!tp]
	\centering
	\footnotesize
	\caption{Input-group ablations (same folds and seeds, retrained without the group). $\Delta$: accuracy of the model without the group minus with it (pp), 2010--2025, with 90\,\% interval. At season end each model has its own memory; at the cut dates both use \yf{}'s memory.}
	\label{tab:inputs}
	\setlength{\tabcolsep}{3pt}
	\begin{tabular}{@{}llrc@{}}
		\toprule
		Model, removed group & Cut & $\Delta$ (pp) & 90\,\% interval \\
		\midrule
		TFT, no MODIS & season end & $-0.09$ & [$-0.36$, 0.18] \\
		TFT, no crop stages & season end & $-0.22$ & [$-0.49$, 0.07] \\
		Ensemble, no MODIS & season end & $-0.23$ & [$-0.41$, $-0.06$] \\
		Ensemble, no MODIS & 31 July & +0.11 & [$-0.06$, 0.29] \\
		Ensemble, no MODIS & 30 June & +0.42 & [$-0.07$, 0.86] \\
		\quad maize + root crops & 30 June & +0.57 & [0.06, 1.09] \\
		\quad spring cereals & 30 June & +1.18 & [0.39, 2.00] \\
		\quad winter cereals + rapeseed & 30 June & +0.08 & [$-0.88$, 0.89] \\
		\bottomrule
	\end{tabular}
\end{table}

\textit{Crops.} \yf{} beats both references for every crop (Table~\ref{tab:percrop}). The ranking of crops is agronomically plausible: the largest skill is for silage maize, sugar beet and winter barley, whose yields depend mostly on rain and soil water in June to August~\cite{peichl2018maize,webber2018diverging} that the inputs measure well, and the smallest for rapeseed, whose swings plausibly depend on pests and winter conditions that the inputs do not see. Within each crop, $R^2$ rises from a mean of 0.34 (normal) to 0.52, so the model explains about a quarter of the within-crop variance that the district normal leaves. No single estimate dominates: the TFT member is more accurate mainly for winter wheat, rye and rapeseed, and XGBoost with memory is level for oats and, in 2016--2025, for maize and the root crops (Fig.~\ref{fig:crops}); in 2010--2015 spring barley is level with the 5-year average.

\textit{Years.} \yf{} beats the normal in all 16 years and the 5-year average in 13, trailing by at most 0.20\pp{} in 2010, 2016 and 2020 (Fig.~\ref{fig:years}); its worst year, 2018, is also its largest gain (85.6 against 74.0\,\%).

\textit{Regions.} \yf{} beats the 5-year average in 309 of the 345 districts with at least 20 estimates (Fig.~\ref{fig:map}). The gain is larger in the eastern states (+3.28\pp{} [1.38, 5.61]) than in the west (+1.49\pp{} [0.86, 2.29]; difference +1.79\pp{} [0.34, 3.46]), within every crop, so it is not a crop-mix effect: the eastern states have more variable yields, and that is where the 5-year average fails most. Across the 13 territorial states the error of \yf{} tracks that of the 5-year average ($r = 0.94$) and recovers about a third of its extra error: hard regions stay hard (Table~\ref{tab:states}).

\textit{Seasons.} In each district-crop series' own worst year (2,204 series with at least eight years), the MAPE of \yf{} is 28.4\,\% against 40.2\,\% for the 5-year average. As an end-of-season detector, a predicted national drop of at least 5\,\% catches 12 of 15 poor crop-years with 14 false alarms in 145 others (Table~\ref{tab:detect}).

Fig.~\ref{fig:crops} and Tables~\ref{tab:years}, \ref{tab:crops_windows} and~\ref{tab:states} give results per crop and window, per year and per state; Table~\ref{tab:inseason} the in-season estimates per crop; Table~\ref{tab:detect} end-of-season detection of poor crop-years (8 of the 14 false alarms at 5\,\% had real drops of 7.1 to 9.3\,\%); Table~\ref{tab:inputs} the input-group ablations and Fig.~\ref{fig:appfig}b the TFT variable-selection weights.

\section{Ridge reference: details}
\label{app:ridge}

\begin{table}[!tp]
	\centering
	\footnotesize
	\caption{Ridge references, all with memory: accuracy (\%) and macro skill, 2010--2025 rolling folds. Guarded pooled: main ridge reference. Per crop: planned sensitivity (valid rolling estimate). Fixed penalty: planned sensitivity using, in every fold, the grid value nearest to the median selected penalty (median 13,891; grid value 17,783), which uses information across folds and is not a valid rolling estimate. Unguarded: the earlier run without guards.}
	\label{tab:ridge}
	\setlength{\tabcolsep}{3pt}
	\begin{tabular}{@{}lrrrr@{}}
		\toprule
		Ridge + memory & 2010--15 & 2016--25 & 2010--25 & Skill \\
		\midrule
		Guarded, pooled & 87.67 & 87.34 & 87.50 & 0.072 \\
		Guarded, per crop & 87.82 & 88.43 & 88.14 & 0.184 \\
		Guarded, fixed penalty & 88.36 & 88.37 & 88.36 & 0.213 \\
		Unguarded, pooled & 87.80 & 87.29 & 87.53 & 0.088 \\
		\midrule
		XGBoost + memory & 87.60 & 88.60 & 88.12 & 0.195 \\
		\yf{} & 88.80 & 88.81 & 88.81 & 0.275 \\
		\bottomrule
	\end{tabular}
\end{table}

The guard plan (\nolinkurl{analysis/ridge/PLAN_guarded.md}, SHA-256 beginning \texttt{3ce9fe2c}) was written and hashed before the guarded run. The plan named the pooled ridge as the main reference and the per-crop and fixed-penalty ridges as sensitivities; the per-crop ridge is also shown in the main tables because it is the stronger comparator. Against the per-crop ridge, \yf{} leads by +0.38\pp{} [0.03, 0.76] in 2016--2025. Guards drop 16 to 21 (near-)constant features per fold, standardise on training rows and clip to $\pm5$. The selected penalties of the guarded pooled ridge range from $10^{-3}$ (2010, the only fold at a grid edge) to $3.2\cdot10^{6}$ (2015); in 2023 it is 0.32, and that fold fails (76.4\,\% with memory) because many test values lie far outside the training range, above all the age of the last LAI composite at the start of the season (838 rows beyond 5 standard deviations), the hot-and-dry indicator and the VPD anomaly. In the 2013 validation year of the 2014 fold the most extreme values were the sowing-stage step, climatic water balance anomalies and heavy-rain indicators; with clipping this fold now selects a penalty of $10^{5}$ and reaches 85.1\,\%. The unguarded run (Table~\ref{tab:ridge}, last ridge row) had four degenerate folds: in 2014 every penalty failed on the validation year (validation error of order $10^{9}$), the penalty went to the top of the grid and the fit reduced to the normal; in 2010, 2016 and 2023 the penalty sat at the bottom of the grid, and 2023 fell to 76.9\,\%. Without 2023, the guarded pooled ridge (88.09\,\%) and XGBoost (88.16\,\%) are level. The per-crop ridge has its penalty at a grid edge for one to three crops in 12 of 16 folds, most often rapeseed, oats and rye. In poor crop-years the per-crop ridge reaches 82.4\,\% and the fixed-penalty ridge 83.1\,\%, against 82.6\,\% for \yf{}.

\section{Operational comparison and frozen forecast}
\label{app:external}

\begin{table}[!tp]
	\centering
	\scriptsize
	\caption{SHA-256 fingerprints of the frozen forecast files (never changed). The 2027 and 2028 files are district normals, since no season data existed.}
	\label{tab:sha}
	\setlength{\tabcolsep}{0pt}
	\begin{tabular}{@{}l@{}}
		\toprule
		Forecast (issued), then its SHA-256 \\
		\midrule
		2026, \yf{} (11 Oct 2026; inputs to 19 Sep 2026) \\
		\texttt{\fontsize{6.4}{7.4}\selectfont 365c9434b67da69fa3a39c77dfb8782d5740fe51ec26205be0b2f1ed90684dcf} \\[1pt]
		2026, iTransformer + memory (9 Oct 2026) \\
		\texttt{\fontsize{6.4}{7.4}\selectfont 42def6161aa824bb1b35988f01fc216c49cd4ccfd0f996115ef97c180a5303ea} \\[1pt]
		2026, v1 (27 Sep 2026) \\
		\texttt{\fontsize{6.4}{7.4}\selectfont 49234718f55fef17e460e499239920ec38b0f8162bee4b0dccef7bac7290251e} \\[1pt]
		2027, district normal (9 Oct 2026) \\
		\texttt{\fontsize{6.4}{7.4}\selectfont 3497b8c9eeeb84ae85e8cd2f7d9b5b5502607b49c1da16c74f870866deebce9e} \\[1pt]
		2027, v1 normal (27 Sep 2026) \\
		\texttt{\fontsize{6.4}{7.4}\selectfont fca9cf9fb9219850cce53feecf3d45504b2b6553e32ac6d5c9a03560101cf944} \\[1pt]
		2028, district normal (11 Oct 2026) \\
		\texttt{\fontsize{6.4}{7.4}\selectfont 3462061f4aa23d3fe1dbd41fff806f0a8ea905d754a056a70f0ab4196e24f739} \\[1pt]
		\bottomrule
	\end{tabular}
\end{table}

\begin{figure*}[!tp]
	\centering
	\includegraphics[width=0.92\textwidth]{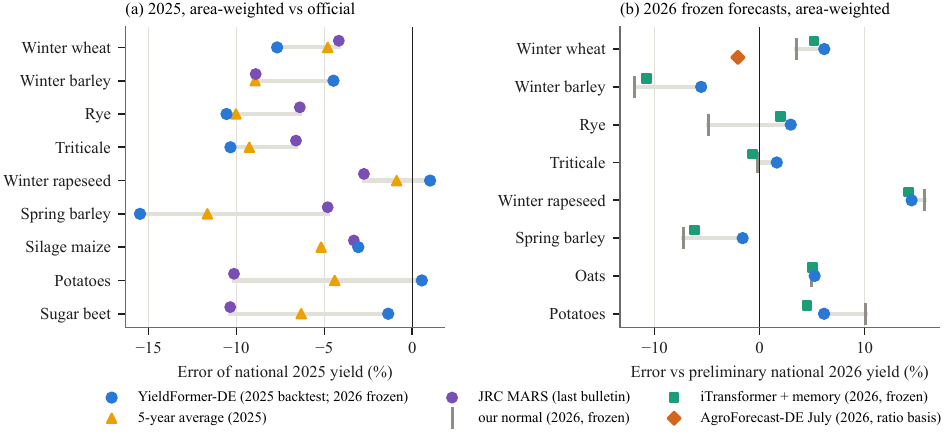}
	\caption{(a) Error of the national 2025 yield against the official figure: last JRC MARS bulletin, \yf{} backtest (district estimates weighted by 2020 census areas) and the 5-year average. (b) Error of the frozen 2026 forecasts against preliminary official national yields, district estimates weighted by 2020 census areas (primary basis, Table~\ref{tab:prelim}); AgroForecast-DE's July wheat forecast is only available on the ratio basis.}
	\label{fig:external}
\end{figure*}

\begin{table}[!tp]
	\centering
	\footnotesize
	\caption{Frozen 2026 forecasts against preliminary official national yields of eight crops: mean absolute error (\%) on three ways of turning district estimates into a national figure. Area: weighted by 2020 census crop areas (primary, as for MARS 2025). Ratio: district mean times the mean 2023--2025 ratio of official to district-mean yields. None: plain district mean. Closer: crops where \yf{} is closer than the frozen normal.}
	\label{tab:prelim}
	\setlength{\tabcolsep}{4pt}
	\begin{tabular}{@{}lrrrrc@{}}
		\toprule
		Basis & \yf{} & iTr.\ + mem. & v1 & Normal & Closer \\
		\midrule
		Area-weighted & \textbf{5.47} & 6.06 & -- & 7.32 & 5/8 \\
		Ratio 2023--25 & \textbf{5.56} & 6.50 & 7.15 & 7.47 & 5/8 \\
		None & 8.21 & 9.11 & 9.82 & \textbf{7.34} & -- \\
		\bottomrule
	\end{tabular}
\end{table}

\textit{JRC MARS, 2025.} Against the last MARS bulletins before harvest for winter crops (August 2025~\cite{jrcmars2025aug}) and spring crops, maize and root crops (September~\cite{jrcmars2025sep}), with our district estimates weighted by 2020 census areas, the mean absolute error over nine crops is 6.1\,\% for \yf{} and 6.4\,\% for MARS, and \yf{} is closer for 5 of 9 crops (Fig.~\ref{fig:external}a). MARS is closer for the cereals and rapeseed (5.6 against 8.3\,\%), \yf{} for maize and the root crops (1.7 against 7.9\,\%), where our backtest used weather up to harvest and MARS did not. 2025 was also a development year for us, while MARS was ex ante. On the district-mean basis the TFT member alone would be closer (4.7 against 5.5\,\% for the ensemble), which we note to show that the ensemble is not the most favourable member here. One season cannot rank the two systems.

\textit{Frozen 2026 forecast.} The preliminary official national yields of eight crops (published in September 2026; for wheat, rapeseed and potatoes see~\cite{bmleh2026ernte,destatis2026ernte}) allow a first check of the frozen forecast at national level (Table~\ref{tab:prelim}). On the primary, area-weighted basis, the same as for MARS 2025, \yf{} has a mean absolute error of 5.5\,\% against 6.1\,\% for the frozen iTransformer with memory and 7.3\,\% for the frozen normal, and is closer than the normal for 5 of 8 crops (Fig.~\ref{fig:external}b). It is close for spring barley, triticale and rye, and too high for rapeseed (+14.5\,\%), winter wheat (+6.2\,\%), potatoes (+6.1\,\%) and oats (+5.2\,\%) in a hot and dry year. Converting district means with the 2023--2025 ratio of official to district-mean yields gives the same ranking; without conversion the plain district mean is worse than the normal, because district means differ systematically from area-weighted national yields. For winter wheat, AgroForecast-DE's July forecast was closer ($-2.1$ against $+6.9\,\%$ on the ratio basis) and had the right sign. These are preliminary national figures for one year; the district-level test follows when Destatis publishes 2026 district yields.

Table~\ref{tab:sha} lists the SHA-256 fingerprints of the frozen forecasts; any reader can check them with \texttt{shasum -a 256} and score the 2026 forecast when Destatis publishes district yields.
\label{app:sha}

\end{document}